\pdfoutput=1
\documentclass[twoside,twocolumn,9pt]{article}
\usepackage{extsizes}
\usepackage[super,sort&compress,comma]{natbib}
\usepackage[left=1.5cm, right=1.5cm, top=1.785cm, bottom=2.0cm, headheight=12pt]{geometry}
\usepackage{mathptmx}
\usepackage{sectsty}
\usepackage{graphicx}
\usepackage{lastpage}
\usepackage[format=plain,justification=justified,singlelinecheck=false,font={stretch=1.125,small,sf},labelfont=bf,labelsep=space]{caption}
\usepackage{float}
\usepackage{fancyhdr}
\usepackage[english]{babel}
\usepackage{array}
\usepackage{droidsans}
\usepackage{charter}
\usepackage[T1]{fontenc}
\usepackage[dvipsnames]{xcolor}
\usepackage{setspace}
\usepackage[compact]{titlesec}
\usepackage{makecell}
\usepackage{booktabs}
\usepackage{gensymb}
\usepackage{listings}
\usepackage{upquote}
\usepackage{hyperref}
\usepackage{orcidlink}

\hypersetup{
  colorlinks=true,
  linkcolor=NavyBlue,
  citecolor=NavyBlue,
  urlcolor=NavyBlue,
  pdftitle={ChemRxnKG: Semantic Data Management for Historical and Sparse Chemical Reaction Data},
  pdfauthor={Quynh D. Tran, Holly L. Schreiber, Meredith A. Francis, Brandon K. Lee, Owen P. Schessler, Erika I. Barcelos, Laura S. Bruckman, Roger H. French}
}

\definecolor{cream}{RGB}{222,217,201}
\definecolor{accentrule}{RGB}{70,95,130}
\definecolor{codebg}{RGB}{248,248,248}
\definecolor{codeframe}{RGB}{210,210,210}
\definecolor{codekw}{RGB}{0,90,156}
\definecolor{codestr}{RGB}{163,21,21}
\definecolor{codecmt}{RGB}{90,110,90}

\lstdefinelanguage{Turtle}{
  sensitive=true,
  alsoletter={@},
  morekeywords={@prefix,a},
  morecomment=[l]{\#},
  morestring=[b]",
  morestring=[s]{<}{>},
}

\lstdefinelanguage{JSON}{
  sensitive=true,
  morestring=[b]",
}

\lstdefinelanguage{SPARQL}{
  sensitive=false,
  morekeywords={PREFIX,SELECT,DISTINCT,WHERE,FILTER,IN,ORDER,BY,TRUE,FALSE,a},
  morecomment=[l]{\#},
  morestring=[b]",
  morestring=[s]{<}{>},
}

\begin{document}

\pagestyle{fancy}
\fancyhf{}
\fancyfoot[C]{\footnotesize\sffamily \thepage\ / \pageref{LastPage}}
\renewcommand{\headrulewidth}{0pt}
\renewcommand{\footrulewidth}{0pt}

\fancypagestyle{plain}{
  \fancyhf{}
  \fancyfoot[C]{\footnotesize\sffamily \thepage\ / \pageref{LastPage}}
  \renewcommand{\headrulewidth}{0pt}
  \renewcommand{\footrulewidth}{0pt}
}
\thispagestyle{plain}

\makeatletter
\renewcommand\LARGE{\@setfontsize\LARGE{15pt}{17}}
\renewcommand\Large{\@setfontsize\Large{12pt}{14}}
\renewcommand\large{\@setfontsize\large{10pt}{12}}
\renewcommand\footnotesize{\@setfontsize\footnotesize{7pt}{10}}
\renewcommand\@biblabel[1]{#1}
\makeatother

\setcounter{secnumdepth}{5}
\renewcommand{\figurename}{\small{Fig.}~}
\sectionfont{\sffamily\Large}
\subsectionfont{\normalsize}
\subsubsectionfont{\bf}
\setstretch{1.125}
\setlength{\jot}{10pt}
\titlespacing*{\section}{0pt}{4pt}{4pt}
\titlespacing*{\subsection}{0pt}{15pt}{1pt}
\setlength{\arrayrulewidth}{1pt}
\setlength{\columnsep}{6.5mm}
\setlength\bibsep{1pt}

\twocolumn[
  \begin{@twocolumnfalse}
    {\color{accentrule}\rule{\textwidth}{1.5pt}}\par
    \vspace{0.8em}
    \sffamily
    \noindent\LARGE{\textbf{ChemRxnKG: Semantic Data Management for Historical and Sparse Chemical Reaction Data}}\par
    \vspace{0.6em}
    \noindent\large{Quynh D. Tran,\orcidlink{0009-0006-4025-1834}\textit{$^{a,c}$} Holly L. Schreiber,\orcidlink{0009-0008-8229-5776}\textit{$^{b,c}$} Meredith A. Francis,\orcidlink{0009-0006-1325-7018}\textit{$^{a,c}$} Brandon K. Lee,\textit{$^{b,c}$} Owen P. Schessler,\textit{$^{b,c}$} Erika I. Barcelos,\orcidlink{0000-0002-9273-8488}\textit{$^{a,c}$} Laura S. Bruckman,\orcidlink{0000-0003-1271-1072}\textit{$^{a,c}$} and Roger H. French\orcidlink{0000-0002-6162-0532}$^{\ast}$\textit{$^{a,b,c}$}}\par
    \vspace{0.4em}
    \noindent\footnotesize\textit{$^{a}$~Department of Material Science, Case Western Reserve University, Cleveland, OH, USA. E-mail: qdt@case.edu; lsh41@case.edu; rxf131@case.edu.}\\
    \textit{$^{b}$~Department of Computer and Data Science, Case Western Reserve University, Cleveland, OH, USA. E-mail: hls92@case.edu; bkl46@case.edu; ops10@case.edu.}\\
    \textit{$^{c}$~The Center of Materials Data Science for Stockpile Stewardship, Case Western Reserve University, Cleveland, OH, USA.}\\
    \textit{$^{\ast}$~Corresponding author.}\par
    \vspace{0.8em}
    {\color{cream}\rule{\textwidth}{0.8pt}}\par
    \vspace{0.6em}
    \noindent\normalsize\textbf{Abstract}\par
    \vspace{0.25em}
    \noindent\normalsize{%
Open-source chemical reaction data for predicting yield, synthesis pathways, and potential precursors is sparse, imbalanced, and heterogeneous, making replication of results more difficult and creating challenges to using data in artificial intelligence and machine learning (AI/ML) applications.
There is a critical need to build linked data for chemical reactions with complete context at scale.
A semantic data management (SDM) framework using ontologies, knowledge graphs, the Resource Description Framework (RDF), and OWL 2 Web Ontology Language was developed to generate RDF linked data as JSON-LDs for chemical reactions.
The \textbf{mds:ChemRxn ontology}, a subdomain ontology developed within the Materials Data Science Ontology (MDS-Onto) framework, was built as a semantic model to describe chemical reaction processes and the relevant inputs, outputs, and analyses at the macroscopic level.
A chemical reaction knowledge graph (\textbf{ChemRxnKG}) containing historical chemical reaction data represented as graph data obtained from The Open Reaction Database (ORD) was mapped to terms in mds:ChemRxn ontology and transformed into RDF triple statements constructed for efficient learning and reasoning.
The ChemRxnKG is a knowledge representation of chemical reactions with enrich metadata and context for organizing and understanding reaction data and results.
The ChemRxnKG contains chemical reaction linked data that can be queried using the SPARQL query language to extract desired reactions for downstream AI/ML graph learning tasks.
\texttt{rxn-rdf-converter}, an open-source Python package, was developed to re-structure and transform chemical reactions from the Open Reaction Database (ORD) Protobuf schema into RDF triples.
A case study using linked reaction data from ChemRxnKG with a graph neural network to predict reaction yield is presented.}\par
    \vspace{0.6em}
    {\color{cream}\rule{\textwidth}{0.8pt}}\par
  \end{@twocolumnfalse} \vspace{0.6cm}
]

\renewcommand*\rmdefault{bch}\normalfont\upshape
\rmfamily

\section{Introduction}\label{sec1} 
	
	Automation in experimentation and innovations in artificial intelligence and machine learning (AI/ML) have created a paradigm shift leading to accelerated discoveries and developments in materials, molecular, and pharmaceutical sciences. 
	Synthetic chemistry in particular is central to the discovery and development of new materials, chemicals, and pharmaceuticals. 
	Chemical solubility, central to synthesis and known to be notoriously difficult to predict, of unknown solvent and solute pairs can be determined with high precision using a trained HASolGNN graph neural network (GNN) model, using, for example, SMILES strings of molecules\cite{Fan2026}. 
	However, given the massive number of possible chemical compounds (estimated as 10$^{60}$ molecules with molecular weight below 500\cite{bohacekArtPracticeStructurebased1996a}) and the parameter space of chemical reactions, the search for a compound with the desirable functional molecular property in this space and for an optimal synthesis pathway is a complex and multi-level challenge that requires massive amounts of data, and advanced probabilities and deterministic approaches, such as complex reasoning, and deep learning methods such as representation learning. 
	This presents an urgent need for AI-ready data that utilizes robust and standardized data management with processing and analysis pipelines to properly extract values and results to accelerate the discovery and development of materials \cite{Scheffler2022, Bradley2024}. 
	A key data management advancement addressing these AI/ML challenges is the transition from traditional relational databases to graph data structures, which underpin ontologies, RDF linked data, semantic reasoning, and graph learning\cite{KG_NeuroSymbolic_2025}. 
	
	Some of common general challenges in data management include: limited recorded metadata leading to irreproducible results, non-existent or limited standards to record and publish data, lack of an unified naming systems for molecules, loss of enterprise knowledge due to changes of personnel within an institution, data locked in proprietary formats and software, and data sharing difficulties due to lack of interoperability \cite{studyprotocol_2025}. 
	These challenges can be alleviated by following the FAIR (Findable, Accessible, Interoperable, Reusable) guiding principles proposed by Wilkinson et al. \cite{wilkinson2016,Wilkinson2020,wilkinsonApplyingFAIRPrinciples2025}. 
	Using FAIR principles, linked metadata and data ( herein referred to as ``(meta)data'') can be generated for autonomous machine processing and analysis using the full stack of mature Semantic Web technologies-Resource Description Framework (RDF), OWL 2 Web Ontology Language, and Linked Data\cite{RDFSyntax2025, OWLPrimer2012, BernersLee2006, bizerLinkedDataStory2023}. 
	RDF Linked data are structured using a graph data model\cite{kuniiGraphDataModel1990a}, and thus have the form of a graph with nodes and edges representing the RDF subject and object entities and their relationship as the predicate between them, respectively. 
    This gives the RDF linked data format, commonly represented using the JSON-LD specification \cite{manuspornyJSONLD11JSONbased2020,jsonforlinkingdatacommunitygroupJSONLDstarDraftCommunity}, the form of subject $\rightarrow$ predicate $\rightarrow$ object, with subject and object as graph nodes, and predicate as the edge between them, all three elements of this RDF triple statement are represented by Uniform Resource Identifiers (URIs)\cite{berners-leeUniformResourceIdentifier2005}. 
	The graph data model and its topology is flexible, new data and terms can be added to a graph without breaking the underlying schema, as happens in traditional relational databases. 
	The complexity and heterogeneity of chemical reaction data makes it undesirable and complex to record data in a relational database, since the diversity and complexity of reactions eschew rigid relational schema approaches. 
	Graph theory and the graph data model offer a unique approach to store chemical reaction data that can break the siloed nature of relational database tables, where new data must fit into existing rigid schemas. 
	
	\subsection{Challenges to Large Scale AI/ML in Chemical Reaction Data}\label{sec11}
		
		Chemical reaction data present additional challenges that impede its utilization in large scale AI/ML pipelines beyond the general challenges of data management. 
        Large-scale open-source chemical reaction datasets are limited; most of the data are stored in proprietary databases such as Reaxys or SciFinder\cite{ReaxysChemistryData,CASSciFinderChemical}, or are held confidential by pharmaceutical and chemical companies \cite{Coley2023}. 
		Furthermore, there is a lack of standards for recording and reporting chemical reactions in the literature. 
		This results in a deficiency of well-documented reactions and an imbalance of reported reactions. 
		More importantly, The lack of incentive to publish failed or low-yield reactions creates a strong publication bias, leaving models to learn almost entirely from successful, high-yield data.
		Imbalanced datasets can lead to biased models with inaccurate predictions \cite{Japkowicz2024}. 
		The most essential metadata required for reproducing experimental results are often missing from the literature given the lack of standards for recording and reporting metadata in the literature that results in an irreproducibility crisis in science \cite{Redman2016}. 
        For example, analytical measurements of compounds (e.g. nuclear magnetic resonance) frequently lack instrumental and operational details to reproducibly generate the results. 
		
		Chemical compound identifiers unique to the chemistry domain pose an additional challenge to building automated AI/ML pipelines. 
        There are many systems for naming and identifying compounds: Simplified Molecular Input Line Entry System (SMILES), International Chemical Identifier (InChI), Self-Referencing Embedded Strings (SELFIES), and International Union of Pure and Applied Chemistry (IUPAC) among a number of systems developed \cite{Weininger_1988, Heller2015, Krenn2020, Skonieczny_2006}. 
        Compounds can also be represented by chemical formulas or chemical structures. 
        For SMILES, IUPAC names, and chemical formulas, it is no guarantee of a one-to-one relationship between individual compound and identifier. 
        Chemical structures cannot be accurately processed and identified by computers. 
        These systematic challenges make it difficult to uniquely identify compounds and manage chemical data at scale in automated pipelines.
        The inherent heterogeneity of chemical reaction data adds another layer of difficulty in processing, analyzing, storing, and learning, as it includes text, figures (e.g., reaction schemes), and numerical data. 
		These challenges lead to difficulties in querying for appropriate reactions, slowing the shift to more automation in chemistry laboratories, and limiting benchmarking datasets for AI/ML development.
		
	\subsection{Open Reaction Database}\label{sec12}
		
		The Open Reaction Database (ORD) is an initiative started in 2019 with the aim of solving many of the data challenges in chemistry and is composed of three components: ord-schema, ord-interface, and ord-data \cite{Coley2021}. 
		The ord-schema is a comprehensive data schema to describe chemical reactions at the macroscopic level and it is built using the Google Protocol Buffer (also known as Protobufs) \cite{ProtocolBuffers,currierProtocolBuffers2022}. 
		The ord-schema is saved as a protoc file---\texttt{reaction.proto}---and must accompany data for de-serialization. 
		Protobufs are in an extensible format that is language- and platform-neutral, and were developed by Google to serialize structured data in a compact binary format that is optimized for long-term storage and minimal disk usage. 
		The protobuf structure used in ORD provides fields to record and track different reaction components: identifiers, inputs, conditions, setup, workups, outcomes, provenance, notes, and observations. 
		The ORD interface is an interactive web editor that enables researchers to submit, browse, and download chemical reaction data in the Google Protocol Buffer format. 
		Researchers can submit either a small number of reactions manually or a large number of reactions via a template hosted by ORD interactive web editor and a spreadsheet containing data of individual experiments. 
		In addition, the ORD interface can be hosted on a private server, since the source code can be found on ORD GitHub \cite{stevenkearnesOpenReactionDatabase2025}. 
		The ORD data contain open-source chemical reaction data extracted from the U.S. Patent and Trademark Office (USPTO) and other pre-proprietary, high-throughput experiments from pharmaceutical companies such as AstraZeneca.  
		The ORD hosts approximately 545 datasets with hundreds to thousands of reactions per dataset. 
		Users can de-serialize chemical reaction data from Protobufs using the Google Protocol Buffers Python API into in-memory data structures such as data frames, dictionaries, or lists in Python to extract, process, and analyze ORD open-source data. 
		
		In this paper, we present a chemical reaction knowledge graph (\textbf{ChemRxnKG}), a knowledge representation for reactions, and a workflow to manage chemical reaction data and develop AI-ready data pipelines for molecular discovery and property prediction tasks. By expanding the work of ORD using ontologies, FAIR, knowledge graphs, and graph databases, this work solves a critical need to describe and discuss reactions without ambiguity at scale in automated systems using a semantic approach. 
	
\section{Semantic Data Management Tools}\label{sec2}

	The Semantic Web is a mature stack of technologies originally proposed by Berners-Lee et al. \cite{Berners2001} with the goal of linking heterogeneous data on the Web. 
	Several components of the Semantic Web are discussed here: RDF, Web Ontology Language (OWL 2), and the Linked Data Principles. 
	
	\subsection{Resource Description Framework star (RDF-star): A Graph Data Model}\label{sec21}
	
		The Resource Description Framework (RDF) is a graph-based data model framework used to describe and link data on the World Wide Web \cite{BernersLee2006,RDFstar_2025,Lassila_2025, RDFSyntax2025}. 
		The RDF expresses the data in a concise syntax using RDF triples composed of a subject, a predicate, and an object. 
		Knowledge and data represented as RDF statements in a knowledge graph can be hosted in an RDF triplestore database, such as Ontotext's GraphDB, and are queried using the SPARQL query language\cite{bishopOWLIM2011,ontotextGraphDB2026}. 
		An RDF triple, also called an RDF statement, expresses a fact and declares that a predicate relation exists between the subject entity and the object entity. 
		The subject of an RDF triple is referred to as a resource and called a node in the graph context. 
		A resource can have an Uniform Resource Identifier (URI) or an Internationalized Resource Identifier (IRI) as a global persistent identifier. 
        If a resource does not have an IRI, which is unique across all IRIs ever generated, it is called a blank node that only has a local identifier.  
		The predicate (the relation) of an RDF triple must be a resource with an IRI. 
		The object of an RDF triple can be another resource with an IRI (a node), a blank node, or a literal value which can be a string or a numerical value. 
		A collection of RDF statements links together to form an RDF graph with nodes representing real-world entities and the relations between them called edges. 
		Isolated data points do not convey meaning, but when expressed in an ordered statement (RDF), they carry specific semantics (i.e., meaning). 
		An RDF graph is flexible and can be expanded by adding new information, data, and knowledge without breaking the existing schema. 
		Recently, W3C has been working on RDF-star, SPARQL-star, and JSON-LD-star, updates to the recommendations that defined RDF 1.1, SPARQL 1.1, and JSON-LD 1.1. 
		These updates to version 1.2 of RDF, SPARQL, and JSON-LD is expected to be published in 2027, and this will enable the expression of statements about statements. 
		For example, RDF-star can express that there is a 70\% possibility that person A is 59 years old much more concisely than the standard reification in RDF 1.1.       
		This is because the RDF-star syntax indicates the clear distinction between metadata and data and reduces the current standard 4-triple reification in RDF 1.1 to only require a single triple in RDF-star \cite{hartig}. 
        RDF triplestore databases, such as GraphDB, have implemented the expected implementations of RDF-star, SPARQL-star and JSON-LD-star, ahead of the formal release of these W3C recommendations, since they provide important and the most modern capabilities of the semantic web\cite{SPARQLExtensionsReference}. 
	
	\subsection{OWL 2 Web Ontology Language} \label{sec22}
	
		OWL 2 Web Ontology Language is a knowledge representation language for the Semantic Web. 
		It was built upon RDF in order to describe classes, instances, properties, and data values that machines can process and reason over using rulesets and First Order Logic\cite{serlesLogicalLevel2024}. 
		OWL 2 enables precise expressions about real world entities using OWL:Class to categorize them via class membership, axioms, and class restrictions. 
		OWL 2 enables declaration of owl:ObjectProperty, which is any relation between instances, owl:AnnotationProperty, which is any relation for annotation purposes only and cannot be used for reasoning, and owl:DatatypeProperty, which is any relation describing an instance and a data value. 
		A densely connected web of entities and their data in the OWL 2 language forms a knowledge representation about a part of the world \cite{OWLPrimer_2012, OWLDoc_2012}. 
		For example, the temperature measured for a sample is an instance entity (Temperature-01) of the temperature class (declared as OWL:Class). 
		It has a relation, an object property, to the sample entity (Sample-01) belonging to the sample class. 
		Temperature-01 has a value of 65.9 and a unit of degree Celsius. 
		OWL 2 enables autonomous deductive reasoning on massive amounts of data using an OWL reasoner such as HermiT\cite{glimmHermiTOWL22014,HermiTReasonerHome}. 
		This opens the door for applications and machines to autonomously act on large sets of data. 
		
	\subsection{RDF Linked Data} \label{sec23}
    
		Linked data are a set of four principles proposed by Berners-Lee et al. to publish large amounts of interconnected data on the Semantic Web for machines to access and process automatically. 
		These principles are as follows\cite{BernersLee2006, OntotextLinked2024}:
		\begin{enumerate} \itemsep -1pt
			\item IRIs are used to distinguish between entities, instead of using names (unambiguous mention of entities). 
			\item IRIs help users and applications navigate between different resources. (URLs and URIs are IRIs, but use a subset of ASCII characters; while IRIs can also use Unicode characters). 
			\item Additional useful information should be provided using RDF standards (to enable machine-processable information). 
			\item Links (URLs) to other related information should also be provided (for machines to fetch related information). 
		\end{enumerate}
		Linked data, while forms a graph, is not sufficient to ensure data interoperability, reusability, and autonomous discovery and integration. 
        It is with RDF linked data that follows the standards of RDF triples and enables data to be autonomously linked, discovered, and integrated by users and applications alike. 
		
	\subsection{Ontology: Basic Formal Ontology \& The Common Core Ontologies}\label{sec31}
	
		An ontology is a set of terms structured within a class hierarchy (similarly to how a taxonomy is a tree-like hierarchy used to classify items). 
		The hierarchy is based on generality, has a formally defined vocabulary, and includes a set of relations between terms. 
		Ontologies are commonly expressed as RDF triples forming a graph with nodes (subjects and objects) and edges (predicates). 
		The relations are critical to understanding and analyzing the connectedness within the data. 
		Top-level ontologies are utilized in ontology engineering to enhance interoperability between ontologies built in different domains. 
		The Basic Formal Ontology (BFO) is a top-level domain-neutral ontology developed by Robert Arp et al. at the University of Buffalo \cite{Arp_Smith_Spear_2015}. 
		BFO was published as an ISO standard for top-level ontologies in 2021\cite{ISO/IEC_2021}. 
		BFO is a realist, concrete ontology which contains general concepts such as ``entity'', ``material entity'', ``process'', ``role'', ``site'', etc., forming a foundation for any scientific domain to construct its lower-level or domain-level interoperable ontology. 
		However, BFO terms are highly abstract, making it difficult to include more practical terms found within a small scientific domain such as Materials Science to connect directly in an 'rdfs:subClassOf' rdfs relationship \cite{RDFSyntax2025}. 
		Thus, a mid-level ontology is generally needed to bridge the gap.
		Common Core Ontologies (CCO) are interoperable mid-level ontologies with BFO and provide more specific terms that low-level and domain ontologies can use to model knowledge in a domain \cite{jensen2024commoncoreontologies}. 
		CCO is built upon and strictly adheres to BFO, has been adopted by the US Department of Defense and US Intelligence as a baseline standard, and has been approved by the IEEE P3195 Ontology Standards Working Group as a mid-level ontology\cite{BFOCCOAdopteda,IEEEP3195Ontology,IEEEP31951Standard}. 
		CCO defines \texttt{cco:ont00000995} ``material artifact'' as ``a material entity that was designed by some agent to realize a certain function'' and \texttt{cco:ont00000958} ``information content entity'' as ``A generically dependent continuant that generically depends on some information bearing entity and stands in relation of aboutness to some entity'' that allow more granularity for domain level terms and description. 
		
		In chemistry and medicine, many ontologies have been developed over the years, including OntoSpecies, Molecular Process Ontology (MOP), Chemical Methods Ontology (CHMO), Chemical Entities with Biological Interest (ChEBI), Name Reaction Ontology (RXNO) etc. \cite{Steinbeck_2016, ColinBatchelor_2020, Kraft_2020, Hastings_2011, Stromert2022, Garay_2022, Wishart2023, Kraft_2023, Batchelor2025}. 
		However, these ontologies are not suitable for our current application either because they are ``core ontologies'' that do not have interoperable class relations that map to BFO and Schema.org or they do not sufficiently model chemical reactions with chemical inputs and outputs to serve as a schema for ord-data.
        Thus, we developed mds:ChemRxn ontology to bridge this gap in the literature. 
		For units, we use terms from the widely used Quantity, Units, Dimensions and Time (QUDT) Ontology \cite{Ray_2025}. 
		
	\subsection{Knowledge Graphs} \label{sec32}
	
		Knowledge graphs are graphs containing knowledge about real-world entities and their relations in a domain represented as RDF triples with a set of nodes and edges \cite{Kejriwal2021, Negro2025}. 
		Examples of large, real-world knowledge graphs include Wikidata, which started as Freebase and then became the Google Knowledge Graph before being transferred to the Wikimedia Foundation \cite{amitsinghalIntroducingKnowledgeGraph2012,WikidataQueryService}. 
        DBpedia and Yago are other large scale public knowledge graphs, and studies of these have informed the semantic web community, and identified opportunities for improvement\cite{zhongComprehensiveSurveyAutomatic2023a}. 
		Many knowledge graphs, such as Wikidata, are built without having a formal ontology defining the terms/classes of nodes, nor the properties of the edges; instead it uses an informal bottom-up ``ontology'' that is extracted from the graph. 
        DBpedia is built with an explicit top-down ontology, the DBpedia Ontology, and harvests information from Wikipedia ``infoboxes'', using this formal ontology\cite{OntologyDBO}. 
        Knowledge graphs that are built without a formal ontology to define the knowledge graph schema are often very useful, but only if their purpose was well understood when being built. 
        In this work, we are focusing on preparing and building the ChemRxnKG knowledge graph as a AI-ready data resource for broad use by the scientific community. 
        Therefore, it is critical to use a formally defined ontology that is interoperable and connects to BFO and schema.org, so we use the Materials Data Science ontology (MDS-Onto), which currently (as of version 0.3.1.71) has over 2600 classes defined, and the ChemRxn domain ontology is a domain of MDS-Onto\cite{Rajamohan2025}. 
        The use of a formal ontology for the ChemRxnKG ensures that the knowledge graph can semantically grow and develop in the future as more people start to use ChemRxnKG and Semantic Science in their research. 
        
		Knowledge graphs are built on the flexible graph topology that enables connections between data points and complex metadata (i.e. context) to provide semantics to the data. 
		This is unlike traditional relational databases, where isolated data points are stored without semantics and users have to establish relationships among data points, variables, and tables using primary and foreign keys in every table since most relationships are not explicit. 
		More importantly, the flexibility of graphs enables links and knowledge graphs to be transferable as the data evolve and expand over time, which is critical especially in the semantic web context, where data change constantly. 
		This is in contrast with relational databases, where the schema is rigid and data does not evolve over time. 
		A knowledge graph provides solid foundational knowledge and a data model for machines to autonomously infer and act upon data. 
		Using a knowledge graph, users can query for things or entities instead of just strings. 
    \begin{figure*}[h!]
        \centering
        \includegraphics[width=0.9\linewidth]{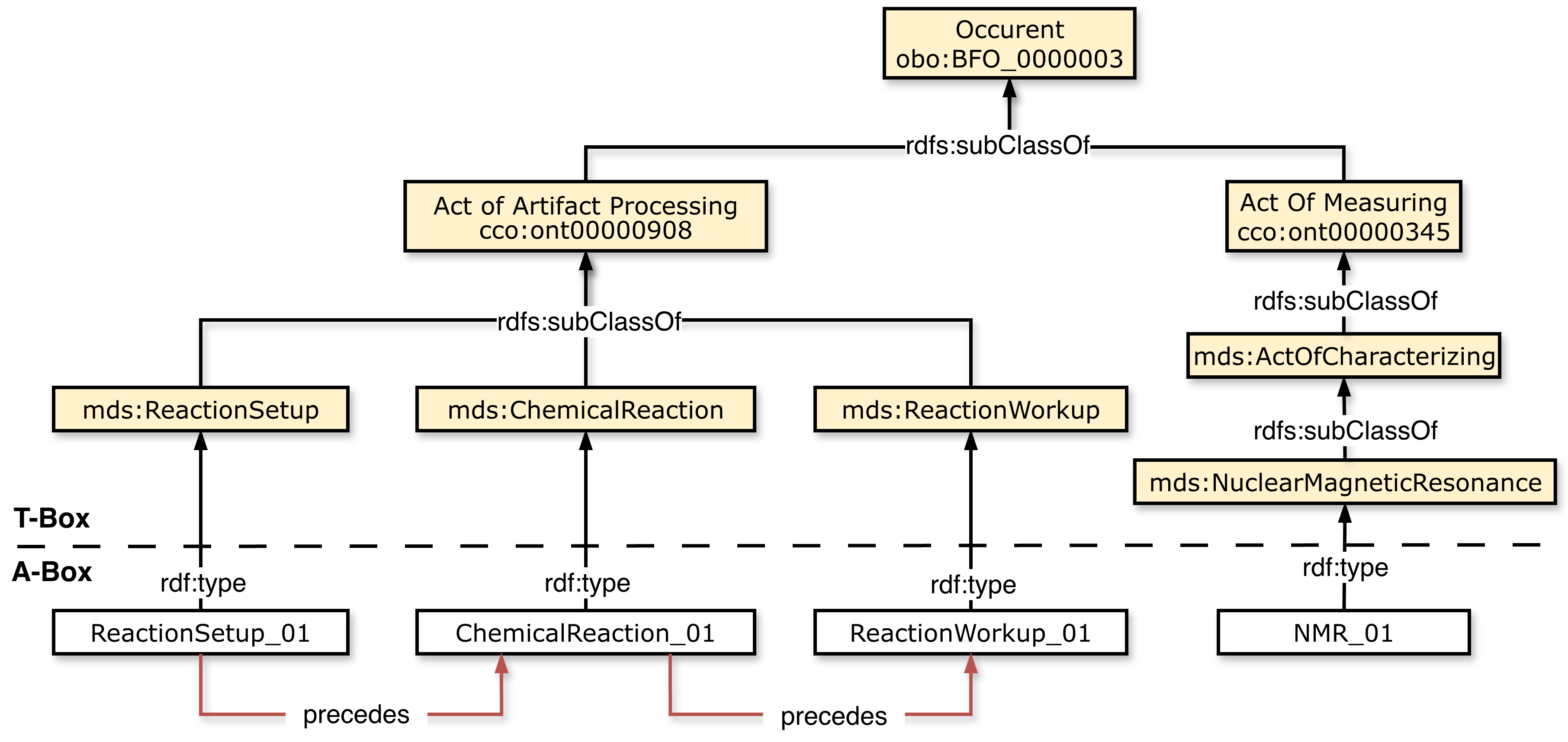}
        \caption{Chemical reaction, reaction setup, reaction workup, and nuclear magnetic resonance processes under BFO/CCO framework. 
        The yellow boxes represent classes and the white boxes are example instances of the corresponding class. 
        The black and red arrows represent relations: \texttt{rdfs:subClassOf} (black arrows) is a relation between classes, \texttt{rdf:type} (black arrows) is a relation declaring an instance belonging to a class, and red arrows (\texttt{obo:BFO\_0000063} ``precedes'') represent relations between instances. }
        \label{fig:processes}
    \end{figure*} 
    
\section{mds:ChemRxn ontology: An ontology to describe chemical reactions}\label{sec4}

	The \textbf{mds:ChemRxn ontology} is a comprehensive semantic model for describing chemical reactions and other related entities at the macroscopic level by incorporating concepts commonly shared among chemists and mapping to every message and field in ord-schema. 
    The chemical reaction is a process central to the mds:ChemRxn ontology, and the compounds and analytical results are the inputs and outputs of that process. 
    The mds:ChemRxn ontology was developed as a domain in the Materials Data Science Ontology (MDS-Onto)  \cite{Rajamohan2025}. 
    The MDS-Onto Ontology is a low-level and modular ontology that describes the Materials Science and Data Science domains, is publicly available, and operates as an open-source project (MDS-Onto Open), allowing researchers in Materials Science, Chemistry, Physics, and related disciplines to share and exchange data using a common foundation\cite{MDSOnto}. 
    The MDS-Onto Open Open-Source Project  models topics in Materials Science---the manufacturing processes, characterizations, and degradation studies of materials---and other related disciplines such as Chemistry \cite{Rajamohan2025}. 
    The mds:ChemRxn ontology aims to resolve the limitations of ord-schema.
    Although the ord-schema is a comprehensive data structure used to describe and store chemical reaction data, it lacks formal definitions and terminology and it does not model the relations between the terms and connections to other domains, i.e., the schema is isolated. 
    The ord-schema does not enable interoperability; data in ord-schema cannot be integrated with data from other domains of different modalities. 
    Manufacturing process data, performance characterization, or degradation results cannot be integrated to be analyzed as a whole beyond reaction results. 
    In addition, the ord-schema contains compound identifiers and amounts for each reaction, but does not contain molecular properties such as melting point, boiling point, hazards, etc. 
    
    \begin{figure*}[h!]
        \centering
        \includegraphics[width=0.9\linewidth]{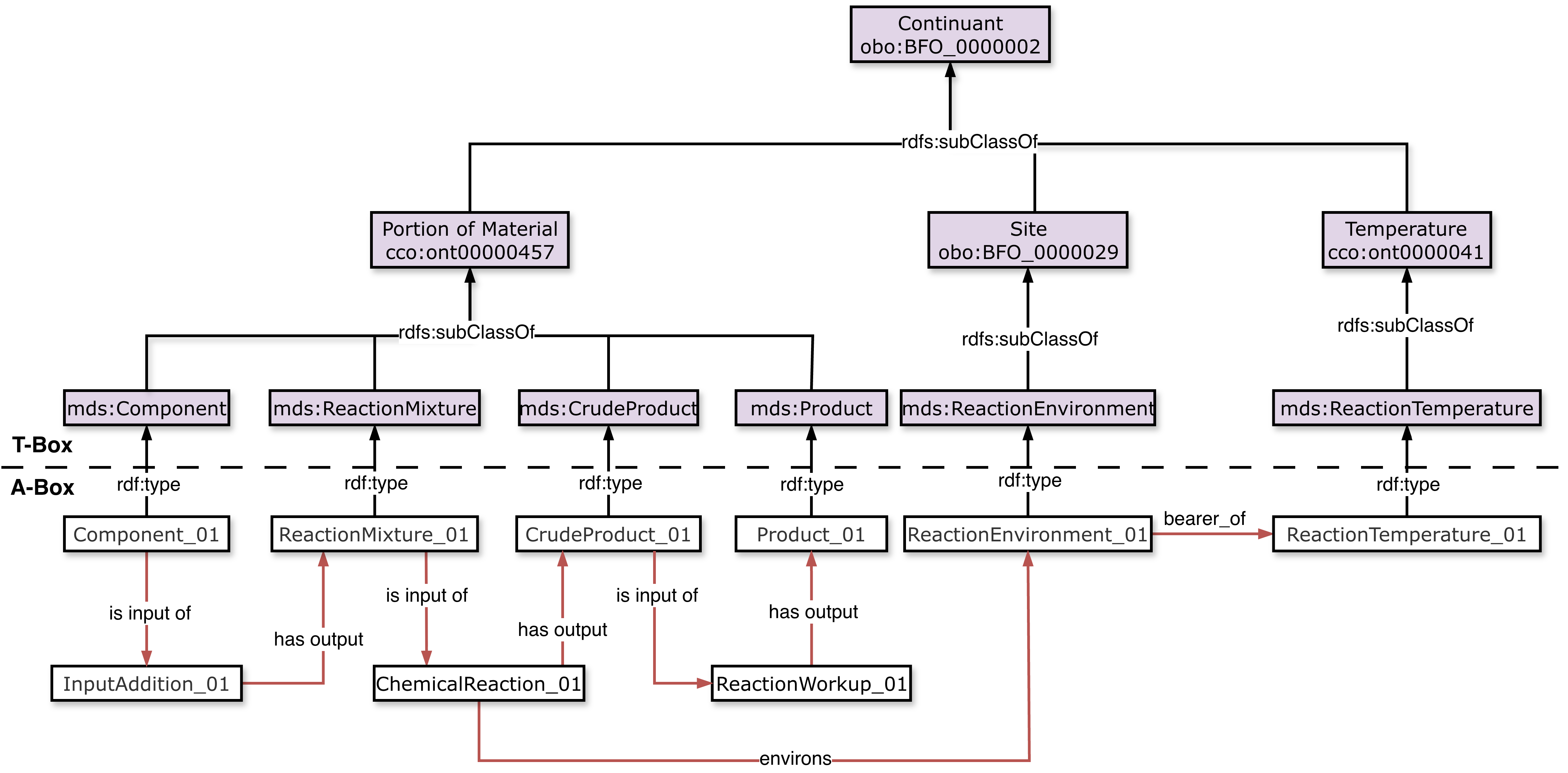}
        \caption{Material entities and processes from BFO/CCO framework and mds:ChemRxn ontology as classes (purple boxes) and example instances (white boxes). 
        The black arrows represent relations between classes and between instances and classes. 
        The red arrows represent relations between instances. }
        \label{fig:material}
    \end{figure*} 
        
	We constructed the mds:ChemRxn ontology, represented as RDF triples, using the OWL 2 language to describe chemical reactions with concepts from the ord-schema to bridge connections and enhance interoperability. 
    As with MDS-Onto, the mds:ChemRxn ontology is an interoperable domain ontology that connects to CCO and BFO as mid-level and top-level ontologies, respectively, and to schema.org and SKOS (Simple Knowledge Organization System) \cite{SKOSSimpleKnowledge,payneResearchData2022}. 
    The mds:ChemRxn ontology also reuses terms from chemistry domain ontologies: \href{https://bioportal.bioontology.org/ontologies/AFO}{Allotrope Merged Ontology Suite} by the \href{https://allotropefoundation.org/}{Allotrope Foundation}, CHEBI, CHMO, and \href{https://evsexplore.semantics.cancer.gov/evsexplore/welcome}{NCI Thesaurus (NCIt)} for the National Cancer Institute (NCI).
    Connecting to BFO, CCO, and chemistry domain ontologies while retaining ord-schema concepts ensure interoperability and comprehensiveness for mds:ChemRxn ontology.
    The mds:ChemRxn ontology models intricate chemical reaction processes from beginning to end, from the preparation of vessels and compounds to the chemical reaction, the reaction mixture and environment, and the workup to the products and analyzes. 
    \texttt{mds:ChemRxn} ontology is built to resolve conceptual differences between BFO/CCO and ord-schema. 
    Using the common MDS-Onto framework, chemical reaction data can be easily integrated with manufacturing or degradation data in other materials science studies. 
    The classes are largely divided into three categories under BFO and CCO: Processes, Material Artifacts, and Information Content Entities. 
    We reuse classes and properties from BFO and CCO whenever possible, per the design rules of MDS-Onto. 
    The sections \textbf{\ref{sec41}}, \textbf{\ref{sec42}}, \textbf{\ref{sec43}} discuss instances where classes in BFO and CCO are insufficient to describe and model chemistry specific concepts and the rationale behind mds:ChemRxn overall structure and domain-specific classes. 
    The object properties in mds:ChemRxn ontology are all reused from BFO and CCO, for example,  \texttt{obo:BFO\_0000063} ``precedes'', \texttt{cco:ont0000184} ``is input of'', and \texttt{cco:ont00001777} ``has process part''. 
    Several datatype properties are created to accommodate TRUE/FALSE fields in ord-schema such as \texttt{mds:isHeterogeneous}, \texttt{mds:isLimiting}, \texttt{mds:formsPrecipitate}, \texttt{mds:isSensitiveToMoisture}.   
        
	\subsection{Processes}\label{sec41}
		There are several main processes in a chemical reaction: the set up prior, the reaction itself, the workups (e.g., purification) of crude products after, and the analysis of the isolated product(s). 
		In addition, there are a number of secondary processes involved and intertwined with these main processes: compound, equipment, and glassware preparations, temperature measurement, addition of inputs, etc. 
        These processes are critical to understand the success and failure of reactions, thus, are formally constructed and defined in our ontology schema.
        \texttt{mds:ChemicalReaction} is the central process representing a chemical reaction and the ``Reaction'' message under the ord-schema. 
        \texttt{mds:ReactionSetup} and \texttt{mds:ReactionWorkup} encompass the processes that precede and follow the reaction, respectively. 
        These are several examples of classes created in mds:ChemRxn as subclasses of \texttt{cco:ont00000908} ``Act of Material Artifact Processing'' in CCO and are shown in \textbf{Fig.~\ref{fig:processes}}. 
        We created a new class, \texttt{mds:ActOfCharacterizing} as a subclass of \texttt{cco:ont00000345} ``Act of Measuring'' to model the process of determining materials properties (optical, structural, thermal, etc.) that are central to chemistry and materials science. 
        \texttt{mds:CompoundPreparation} and \texttt{mds:VesselPreparation} model compound, equipment, and glassware preparations and are sub-processes within \texttt{mds:ReactionSetup}.  

	\subsection{Material Artifacts}\label{sec42}
	
		In the context of a chemical reaction, compounds or molecules are physical inputs and outputs of a chemical reaction process. 
        Thus, they are modeled as subclasses of \texttt{cco:ont00000995} ``Material Artifact'' class from CCO. 
		This includes compounds, glassware, equipment, and products. 
		We make a clear distinction between a compound and a solvent, reactant, or catalyst in \textbf{mds:ChemRxn ontology}, . 
		A solvent is not a particular compound, but rather a function that a compound takes on in a particular chemical reaction. 
		Thus, solvent, catalyst, reactant, reagent, and standard are terms categorized as subclasses of \texttt{cco:ont00000323} ``Artifact Function'' from CCO to make the difference clear. 
        This modeling strategy enables a compound such as water to take on separate functions in separate reactions, for example, water can have a solvent function in reaction A and a base or acid function in reaction B. 
        The identity of water remains constant but its function differs. 
        We also make a design choice to differentiate between a component and a compound in mds:ChemRxn. 
        A compound, e.g. water, can be used in many different reactions but a component water in a specific reaction is modeled as a different entity to another water component in a different reaction. 
        This design choice enables components to have different attributes such as temperature and be in different separate processes. 
        In reality, two water entities involved in two different reactions are composed of distinct water molecules, thus, differentiating between component and compound allows us to model this accurately. 
		We added a \texttt{mds:ReactionMixture} class, which is not a concept in ord-schema, to designate the solution of components prior to and during a chemical reaction. 
		Under the BFO/CCO framework, a process is defined as that which changes over time and cannot bear any quality. 
		Chemists frequently discuss a reaction temperature as a process that is done at a particular temperature; however, it is not the process that bears that temperature quality but rather the chemical solution or the reaction environment that bears the temperature quality. 
		Thus, we created a \texttt{mds:ReactionEnvironment} class to attribute the reaction conditions inside a vessel, such as the reaction temperature, the reaction pressure, the illumination condition, etc. 
		A new class, \texttt{mds:CrudeProduct}, which is not considered in the ord-schema, is introduced in the mds:ChemRxn ontology to describe the raw output of a chemical reaction before any workup or purification is done. 
		This \texttt{mds:CrudeProduct} class keeps track of the transformed reaction system after a chemical reaction is completed and is distinct from a purified \texttt{mds:Product} class. 
		\textbf{Fig.~\ref{fig:material}} shows an example of \texttt{mds:Component}, \texttt{mds:ReactionMixture}, \texttt{mds:CrudeProduct}, \texttt{mds:Product}, \texttt{mds:ReactionEnvironment}, and \texttt{mds:ReactionTemperature} classes.  
		It also shows the instances of those classes and how they are connected via OWL 2 object properties (as predicates or graph edge relationships) such as \texttt{cco:ont00001841} ``is input of'', \texttt{cco:ont00001986} ``has output'', \texttt{obo:BFO\_0000196} ``bearer of'', and \texttt{obo:BFO\_0000183} ``environs'' from the BFO/CCO framework. 
    \begin{table}[h]
		\small
		\caption{Top ten named reactions (raw, heterogeneous strings extracted directly from upstream ORD data) with the total number of reactions. }
		\label{tab:namedrxn}
		\begin{tabular*}{0.48\textwidth}{@{\extracolsep{\fill}} r l r}
			\toprule
			\textbf{Rank} & \textbf{Reaction Name} & \textbf{Reactions} \\
			\midrule
			1 & Suzuki-Miyaura cross-coupling & 5760 \\
			2 & Buckwald-Hartwig amination & 4312 \\
			3 & Buchwald-Hartwig amination & 768 \\
			4 & \makecell[l] {Ni-catalyzed C(sp2)-C(sp2) \\ Suzuki-Miyaura coupling} & 450 \\ 
			5 & \makecell[l] {1.3.2 [N-arylation with Ar-X] \\ Chloro Buchwald-Hartwig amination} & 290 \\
			6 & Suzuki Coupling & 289 \\ 
			7 & \makecell[l] {1.3.1 [N-arylation with Ar-X] \\ Bromo Buchwald-Hartwig amination} & 262 \\ 
			8 & Imidazole Arylation & 256 \\  
			9 & Buchwald-Hartwig etherification & 192 \\ 
			10 & Styrene Mizoroki-Heck & 96 \\  
			\bottomrule
		\end{tabular*}
	\end{table}

	\begin{table}[h]
		\small
		\caption{The top ten classes with the highest number of instances in ChemRxnKG. The total number of instances of \texttt{mds:CompoundName} does not represent the total number of compounds in the dataset since compound names are not unique identifiers. }
		\label{tab:classes}
		\begin{tabular*}{0.48\textwidth}{@{\extracolsep{\fill}}lll}
			\toprule
			\textbf{Rank} & \textbf{Class} & \textbf{Instances (millions)} \\
			\midrule
			1 & \texttt{mds:CompoundName} & 7.0 \\
			2 & \texttt{mds:SMILES} & 6.7 \\
			3 & \texttt{mds:Component} & 6.2 \\
			4 & \texttt{mds:InChI} & 6.0 \\
			5 & \texttt{cco:ReactantArtifactFunction} & 3.5 \\
			6 & \texttt{mds:InputAddition} & 2.7 \\
			7 & \texttt{mds:Product} & 2.1 \\
			8 & \texttt{mds:AnalyticalResult} & 1.7 \\
			9 & \texttt{cco:SolventArtifactFunction} & 1.2 \\
			10 & \texttt{mds:ChemicalReaction} & 1.0 \\ 
			\bottomrule
		\end{tabular*}
	\end{table}
		
	\subsection{Information Content Entities}\label{sec43}
	
		A new class \texttt{mds:AnalyticalResult} is introduced in the \textbf{mds:ChemRxn ontology} as a subclass of \texttt{cco:ont0000\-0958} ``Information Content Entity'' from CCO to describe a result calculated or generated from a measuring process, using a more domain-informed name for this class. 
		\texttt{mds:AnalyticalResult} indicates a derived result, which is more specific than a generic information content entity such as the temperature set point for a reaction. 
		Measurement terms under the ord-schema are subclasses of the \texttt{mds:AnalyticalResult} class and include temperature, pressure, and product measurements. 
        These measurement classes are categorized under ``Information Content Entity'' to distinguish a measurement from the actual physical property, which is a dependent continuant, and to align properly with BFO. 
		The crude product and product quantity and quality are analyzed using a number of characterization methods such as Nuclear Magnetic Resonance (NMR), Matrix-based Laser Desorption/Ionization (MALDI), and mass spectroscopy (MS). 
		The results from these analyses are all instances of the \texttt{mds:AnalyticalResult} class in the mds:ChemRxn ontology. 
    \begin{figure}[t!]
        \centering
        \begin{lstlisting}[language=Turtle]
@prefix cco: <http://www.commoncoreontologies.org/> .
@prefix mds: <https://cwrusdle.bitbucket.io/files/MDS_Onto/index-en.html#> .
@prefix rdfs: <http://www.w3.org/2000/01/rdf-schema#> .
@prefix owl: <http://www.w3.org/2002/07/owl#> .
@prefix xsd: <http://www.w3.org/2001/XMLSchema#> .
@prefix skos: <http://www.w3.org/2004/02/skos/core#> .

mds:ChemicalReaction a owl:Class ;
    rdfs:label "ChemicalReaction"@en ;
    rdfs:subClassOf cco:ont00000908 ;
    skos:altLabel " " ;
    skos:definition "A process that results in the interconversion of chemical species. Chemical reactions may be elementary reactions or stepwise reactions. (It should be noted that this definition includes experimentally observable interconversions of conformers.) Detectable chemical reactions normally involve sets of molecular entities as indicated by this definition, but it is often conceptually convenient to use the term also for changes involving single molecular entities (i.e. \"microscopic chemical events\").[IUPAC]"@en ;
    mds:hasStudyStage "Synthesis" ;
    mds:inDomain mdsdom:Reactions ;
    cco:ont00001754 "https://doi.org/10.1351/goldbook.C01033"@en .
    
mds:Component a owl:Class ;
    rdfs:label "Component"@en ;
    rdfs:subClassOf bfo:CHEBI_24431 ;
    skos:altLabel "";
    skos:definition "In a chemical reaction context, a component is a constituent of a mixture where the amount or concentration of which can be varied independently. The number of components in a given system is the minimum number of independent species necessary to define the composition in all the phases of a system. It may vary with external conditions since additional chemical equilibria reduce the number of components. The term component is also often used in the more general sense as defined here under constituent. [IUPAC]"@en ;
    mds:hasStudyStage "Sample" ;
    mds:inDomain mdsdom:Formulation,
        mdsdom:Reactions ;
    cco:ont00001754 "https://doi.org/10.1351/goldbook.C01209"@en .

mds:AnalyticalResult a owl:Class ;
    rdfs:label "AnalyticalResult"@en ;
    rdfs:subClassOf cco:ont00000958 ;
    skos:altLabel " " ;
    skos:definition "An analytical result is an information content entity that is about the outcome of an analysis process. The analysis process can be a characterization method (UV-VIS or NMR) or a data analysis method such as calculating the mean/average."@en ;
    skos:example "In the chemical reaction context, an analytical result is an information content entity that is about a product (output) of a chemical reaction process determined by a measuring process such as percentage yield calculated via the mass measured."@en ;
    mds:hasStudyStage "Analysis",
        "Result" ;
    mds:inDomain mdsdom:Reactions .
        \end{lstlisting}
        \caption{Three examples of classes created in mds:ChemRxn ontology in each of the three categories discussed: a process, a material artifact, and an information content entity. }
        \label{fig:onto}
    \end{figure}
    
\section{ChemRxnKG: Chemical Reaction Knowledge Graph} \label{sec5}

	A chemical reaction knowledge graph (\textbf{ChemRxnKG}) was constructed as RDF triples using historical chemical reaction datasets from the Open Reaction Database, \textbf{mds:ChemRxn ontology} as the semantic data model, and the Python package \texttt{rxn-rdf-converter} we have developed \cite{rdf-Tran-2025,quynhd.tranRxnrdfconverter2026}. 
    Semantics in the ChemRxnKG is provided by the ontology schema mds:ChemRxn that the knowledge graph is built upon. 
    A simple 'Reaction' message in ord-schema does not carry the semantics and the hierarchical taxonomy in relation to other messages like the classes in mds:ChemRxn do. 
	The ChemRxnKG is composed of 170 million RDF triples (166,889,546 statements) with 62 million nodes from 1,068,792 reactions. 
	This dataset contains organic reaction data, which are based on reactions formed with carbon-based starting materials, from USPTO patents from 1976 to 2016 (1,055,049 reactions) and a small fraction of named reaction data (13,743 reactions).  
	\textbf{Table~\ref{tab:namedrxn}} shows the most common reaction names (as raw input strings) extracted directly from upstream ORD data in the 'All Named Reactions SPARQL' query. 
	Some named reactions include: Mizoroki-Heck, Buchwald-Hartwig amination, Sonogashira coupling, Imidazole Arylation, Ni-catalyzed C(sp2)-C(sp2) Suzuki-Miyaura coupling, Nickel-catalyzed reductive cross-coupling, and Suzuki-Miyaura coupling \cite{Wade_Simek_2017}.  
    Variations of the 'Buchwald-Hartwig amination' (rank \#2, \#3, \#5, \#7) and 'Suzuki Coupling' (rank \#1, \#6) illustrate the need for normalization of reaction names in the uncurated literature, which is not enforced in ord-interactive submission pipeline. 
    \textbf{Table~\ref{tab:classes}} shows the top ten classes---discussed in \textbf{Section~\ref{sec4}}---and the number of instances, in millions, in each class. 
		
	\begin{figure}[h!]
		\centering
		\includegraphics[width=\linewidth]{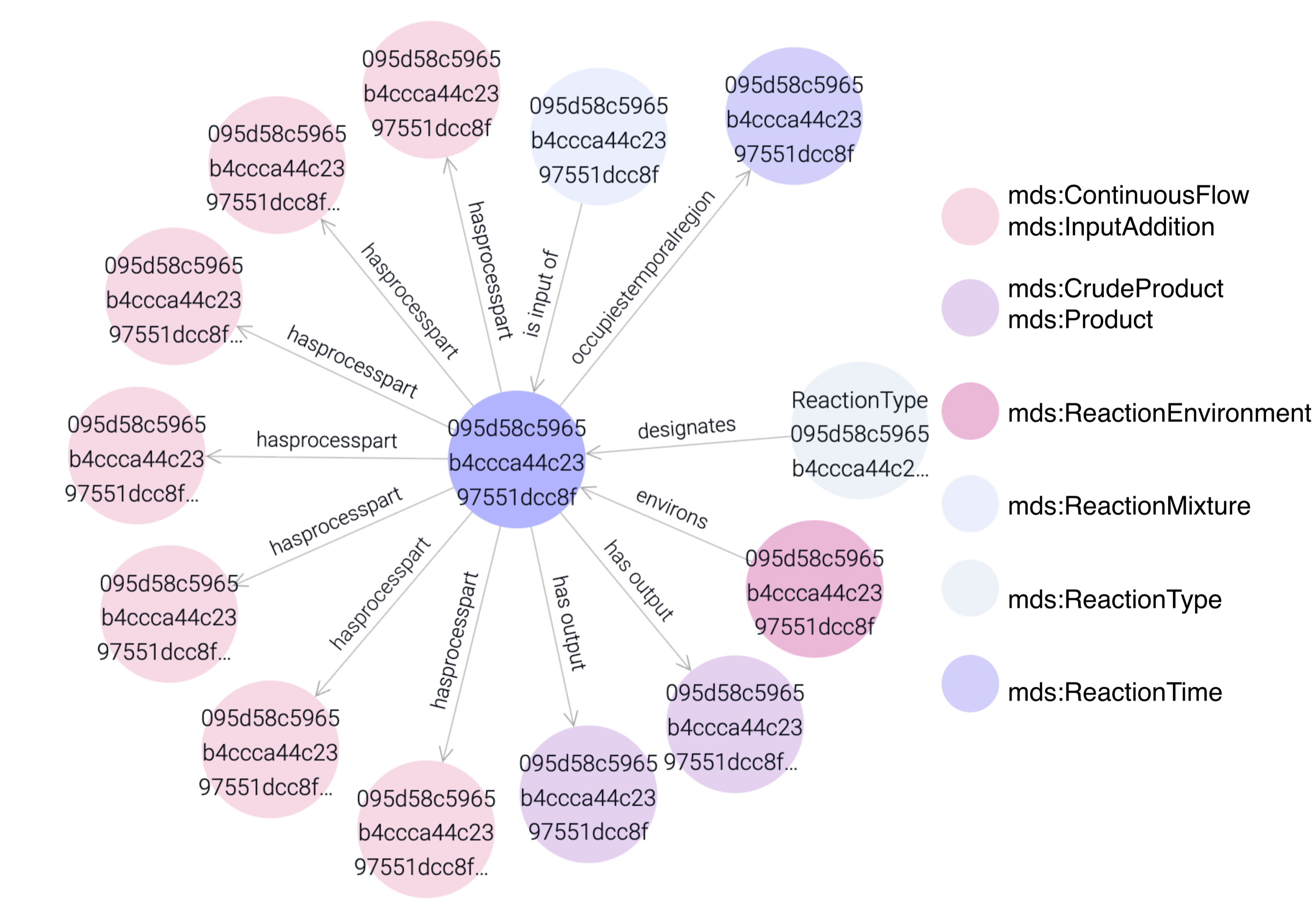}
		\caption{One reaction in ChemRxnKG (central node) and all of the related knowledge about it as linked nodes. 
        Classes/types of the nodes are annotated by the legend. 
        In graphDB visual graph, node colors are dictated by the type of edge, thus, \texttt{mds:ContinuousFlow} and \texttt{mds:InputAddition} nodes are the same color and \texttt{mds:CrudeProduct} and \texttt{mds:Product} are the same color. 
        Node IDs are re-used from the raw ord-data reaction ID strings. }
		\label{fig:chemkg}
	\end{figure}
	\begin{figure}[t!]
		\begin{lstlisting}[language=JSON]
{
"@context": {
    "cco": "https://www.commoncoreontologies.org/",
    "mds": "https://cwrusdle.bitbucket.io/files/MDS_Onto/index-en.html#",
    "qudt": "http://qudt.org/schema/qudt/"
},
"@graph": [
{"@id":"https://cwrusdle.bitbucket.io/mds/ChemicalReaction.095d58c5965b4ccca44c2397551dcc8f",
"@type": "mds:ChemicalReaction",
  "cco:ont00001777": [
    {"@id": "https://cwrusdle.bitbucket.io/mds/InputAddition.095d58c5965b4ccca44c2397551dcc8f_ArylHalide" },
    {"@id": "https://cwrusdle.bitbucket.io/mds/InputAddition.095d58c5965b4ccca44c2397551dcc8f_Solvent_1" },
    {"@id": "https://cwrusdle.bitbucket.io/mds/InputAddition.095d58c5965b4ccca44c2397551dcc8f_LigandinSolvent" },
    {"@id": "https://cwrusdle.bitbucket.io/mds/InputAddition.095d58c5965b4ccca44c2397551dcc8f_BaseinSolvent" },
    {"@id": "https://cwrusdle.bitbucket.io/mds/InputAddition.095d58c5965b4ccca44c2397551dcc8f_BoronateinSolvent" },
    {"@id": "https://cwrusdle.bitbucket.io/mds/InputAddition.095d58c5965b4ccca44c2397551dcc8f_CatalystinSolvent" },
    {"@id": "https://cwrusdle.bitbucket.io/mds/FlowConditions.095d58c5965b4ccca44c2397551dcc8f"}
    ],
  "cco:ont00001986": [
    {"@id": "https://cwrusdle.bitbucket.io/mds/CrudeProduct.095d58c5965b4ccca44c2397551dcc8f"},
    {"@id": "https://cwrusdle.bitbucket.io/mds/Product.095d58c5965b4ccca44c2397551dcc8f_FDTIMQRDPFSSCS-UHFFFAOYSA-N" }
    ],
      "mds:formsPrecipitate": "None",
      "mds:isExothermic": "None",
      "mds:isHeterogeneous": "None",
      "mds:isSensitiveToLight": "None",
      "mds:isSensitiveToMoisture": "None",
      "mds:isSensitiveToOxygen": "None",
      "mds:offGasses": "None",
      "mds:procedureDetails": "None",
      "mds:safetyNotes": "None",
  "obo:BFO_0000199": {
        "@id": "https://cwrusdle.bitbucket.io/mds/ReactionTime.095d58c5965b4ccca44c2397551dcc8f" }
        },
    ]
}
	\end{lstlisting}
	\caption{An example JSON-LD entry from ChemRxnKG for the graph shown in Figure ~\ref{fig:chemkg}.}
	\label{fig:jsonld}
\end{figure}
	The ChemRxnKG is composed of 166,889,546 explicit statements with 146 implicit statements for a total of 166,889,692 statements. 
	Enriched with MDS-Onto, ChemRxnKG expands with 264,612,180 implicit statements for a total of 431,515,186 RDF triples. 
	The total expansion ratio is defined as the total number of statements divided by the number of explicit statements and equals 3. 
	This total expansion ratio implies the capability of the underlying OWL reasoner in graphDB to deduce new facts from existing facts in the ChemRxKG and MDS-Onto Ontology. 
	An example of a reaction with its connected processes and related information from ChemRxnKG is shown as a graph in \textbf{Fig.~\ref{fig:chemkg}} and as JSON-LD text in \textbf{Fig.~\ref{fig:jsonld}}. 
    A subset of the ChemRxnKG can also be downloaded as JSON-LDs from \href{https://doi.org/10.17605/OSF.IO/5ECSF}{OSF} and visualized using our  \href{https://cwrusdle.bitbucket.io/docs/Visualizer.html}{JSON-LD Lightweight Visualizer} available as part of the MDS-Onto Open toolbox\cite{erikai.barcelosMDSOntoOpenSource2026}.

	\subsection{Semantic Data Management (SDM) for Semantic Reasoning} \label{sec52}
	
		The \textbf{ChemRxnKG}, RDF, and OWL 2 enable semantic data management (SDM) by linking related knowledge about reactions in a centralized graph database\cite{akissiangedominiqueyaoDataDrivenAnalysisPhotovoltaic2025,hoseiniSurveySemanticData2024,tanDigitalEvolutionNovo2025}. 
		Under the flexibility of a graph data model or schema, adding new reactions and expanding the \textbf{mds:ChemRxn ontology} semantic schema will not break the existing schema. 
		The semantic data management approach using linked data breaks the siloed  files and enables deep learning and semantic reasoning across a large set of diverse reactions. 
		Using GraphDB RDF triplestore graph database, we discovered a total of 13,000 reactions with named reaction types in the ORD datasets. 
		\textbf{Table~\ref{tab:namedrxn}} shows the top ten named reactions with the total number of reactions in each category.  
		The SDM framework underlying ChemRxnKG enables researchers to link reaction metadata and data and ensure that no data is lost in isolated \texttt{.csv} files.  
		Multi-hop semantic reasoning can be done on ChemRxnKG to connect each reaction to the input compounds, products, and any analytical result. 
		With mds:ChemRxn ontology as the semantic model, ChemRxnKG retains the semantics of data pieces such as ``the reaction temperature'', ``the input compound'', etc. and how they are related to a ``chemical reaction''.  
		Data within ChemRxnKG can also be validated using established semantic rulesets and SHACL(Shapes Constraint Language) constraints such as ``all components must have an amount value and unit'' and ``all reactions must have at least one input component''. 
		These semantic or inference rulesets, such as RDFS, RDFS-Plus, and OWL-Horst, help define the semantic reasoning assessed, and consist of sets of axiomatic triples, consistency checks, and entailment rules\cite{ontotextGraphDB2026}. 
		
	\subsection{SPARQL Query Language} \label{sec54}
	
		SPARQL is a recursive acronym for ``SPARQL Protocol and RDF Query Language'' used to query and manipulate RDF data of the Semantic Web\cite{Lassila_2025}. 
		It is analogous to SQL query used with traditional relational databases, but it is used to query RDF triples via an SPARQL endpoint of a graph database. 
		Shown in \textbf{Fig.~\ref{fig:query1}} is a sample query that searches for all reactions that are identified with a named reaction or a reaction type (competency question \#2), all of the components in those reactions with their respective SMILES strings, amounts added to the reaction, and the reaction temperature. 
		In addition, the product(s) and the SMILES strings and yields are also included. 
        This query generates 13,743 matches in 0.2 seconds across 170 million triples. 
    	The ability to SPARQL query on \textbf{ChemRxnKG} allows scientists to search for chemical reactions they are interested in, along with all the information related to those reactions. 
    	In a traditional workflow with spreadsheets, the information on reactions is divided into separate files across different local computers (e.g. product analysis data is stored on instrument computer), making it difficult to gather all of the necessary information for analysis---the ``data'' are not semantically structured to allow reasoning by the relationships between terms. 
        Querying data at this scale is easily accomplished with linked data in a graph database compared to ord-data in Protobufs, which requires de-compression and extraction of large datasets to memory. 
            The results can be exported as a \texttt{.csv} or, \texttt{.json} file, etc. 
		\begin{figure}[t!]
        	\begin{lstlisting}[language=SPARQL]
PREFIX mds: <https://cwrusdle.bitbucket.io/files/MDS_Onto/index-en.html#>
PREFIX cco: <https://www.commoncoreontologies.org/>
PREFIX rdf: <http://www.w3.org/1999/02/22-rdf-syntax-ns#>
PREFIX obo: <http://purl.obolibrary.org/obo/> 

SELECT DISTINCT ?reaction ?reactionType ?amountValue ?amountUnit 
                ?component ?smiles ?productUnit ?procedureDetails
                ?reactionRole  ?tempValue ?tempUnit ?productSmiles ?productPercent 
WHERE {
    # 1. Find all Chemical Reactions
    ?reaction rdf:type mds:ChemicalReaction ;
        cco:ont00001777 ?inputAddition ; #has process part
        cco:ont00001986 ?product ; #has output
        mds:procedureDetails ?procedureDetails.
    ?inputAddition a mds:InputAddition .
    # 2. find a Reaction Type string
    ?typeResource rdf:type mds:ReactionType ;
        cco:ont00001916 ?reaction ; #designates
        cco:ont00001765 ?reactionType . #has text value
    # 3. find all components 
    ?component a mds:Component ;
        cco:ont00001841 ?inputAddition . #is input of
    # 4. find the amount value and unit of each component 
    ?amountResource obo:BFO_0000197 ?component ; #inheres in
        cco:ont00001769 ?amountValue ; #has decimal value
        cco:ont00001863 ?amountUnit . #uses measurement unit
    # 5. find the smiles string for each component. 
    ?smilesResource a mds:SMILES ;
        cco:ont00001916 ?component ; #designates
        cco:ont00001765 ?smiles . #has text value
    # 6. find the correct reaction environment with the temperature
    ?reactionEnvironment a mds:ReactionEnvironment;
        obo:BFO_0000183 ?reaction ; # environs
        obo:BFO_0000196 ?reactionTemp. # bearer of   
    # 7. get reaction role and filter for only specific types  
    ?reactionRole obo:BFO_0000197 ?component ;
        a ?roleType.
    FILTER (?roleType IN (cco:ont00000808 , #reactant 
                          cco:ont00000267 , #catalyst
                          cco:ont00001160 , #solvent 
                          mds:ReagentArtifactFunction ) ) #reagent
    # 8. find the reaction temperature
    ?reactionTemp a mds:ReactionTemperature .
    ?temperaturemeasurement a mds:AnalyticalResult;
        cco:ont00001808 ?reactionTemp ; #is about
        cco:ont00001769 ?tempValue; #has decimal value
        cco:ont00001863 ?tempUnit. #uses measurement unit
    # 9. find the reaction product    
    ?productMeasurement a mds:AnalyticalResult ;
        cco:ont00001808 ?product ; #is about
        cco:ont00001769 ?productPercent ; #has decimal value
        cco:ont00001863 ?productUnit . #uses measurement unit
    ?product a mds:Product ;
        mds:isDesiredProduct TRUE .
    ?smilesproduct rdf:type mds:SMILES ;
        cco:ont00001916 ?product ; #designates
        cco:ont00001765 ?productSmiles . #has text value
}
ORDER BY ?reactionType
            \end{lstlisting}
            \caption{An example of a SPARQL query to find all named reactions, their components with SMILES strings and amounts, their reaction temperatures, and products with SMILES strings and yields. }
			\label{fig:query1}
        \end{figure}
    For users without experience with the SPARQL language, graphDB has a ``Talk To Your Graph'' function that translates natural language inputs from users to SPARQL queries to interact with complex graphs. 
    Documentation and examples of ``Talk To Your Graph'' can be found at \href{https://graphdb.ontotext.com/documentation/11.5/talk-to-graph.html}{https://graphdb.ontotext.com/documentation/11.5/talk-to-graph.html}. 
	
	\begin{table*}
		\small
		\caption{SPARQL queries with their descriptions, the number of matches or result, and the query time}
		\label{tab:benchmarking}
		\begin{tabular*}{\textwidth}{@{\extracolsep{\fill}}llll}
			\toprule
			\textbf{SPARQL Query Name} & \textbf{Description} & \textbf{Matches or Result} & \textbf{Query Time} \\
			\midrule
			All Reactions & \makecell[l]{Query for the total number of reactions  in the ORD dataset} & 1,068,792 & 48 seconds \\
			All Named Reactions & \makecell[l]{Query for the total of named reactions \\ (categorized as  'Reaction Type' in ord-schema)} & 13,743 & 8.4 seconds \\
			\makecell[l]{Desired Products \\ in Named Reactions} & \makecell[l]{Query for all of the input  compounds,\\ the reaction temperatures,\\ the desired products, and the yields in the named reactions} & 15,428 & 5.3 seconds \\
			Suzuki Couplings & 	\makecell[l]{Query for all of the products and their percentage yields \\ from Suzuki coupling reactions in the ORD} & 3,757 & 0.8 seconds\\
			Total nodes & 	\makecell[l]{Query for the total number of nodes in \textbf{ChemRxnKG}} & 61,915,992 & 10 minutes 6 seconds \\
			Graph density & \makecell[l]{Query for the average number \\ of edges connected to a node} & $10^{-8}$ & 5 minutes 8 seconds \\
			\bottomrule
		\end{tabular*}
	\end{table*}
	
	\subsection{Competency Questions} \label{sec51}
	
		Competency questions are frequently used to determine and understand how the goals and scope of an ontology fit the needs of general stakeholders (or intended users of the ontology) \cite{McGuinness_2001}.  
        Below is a list of chemical reaction related competency questions that can be answer using \textbf{ChemRxnKG} and the \textbf{mds:ChemRxn ontology} that are commonly asked by chemists when conducting reaction experiments: 
		\begin{figure}[t!]
		    \centering
		    \begin{lstlisting}[language=SPARQL]
PREFIX mds: <https://cwrusdle.bitbucket.io/files/MDS_Onto/index-en.html#>
PREFIX cco: <https://www.commoncoreontologies.org/>
PREFIX rdf: <http://www.w3.org/1999/02/22-rdf-syntax-ns#>
PREFIX obo: <http://purl.obolibrary.org/obo/> 

SELECT DISTINCT ?reaction ?reactionType ?component ?smiles 
                ?productSmiles ?productPercent ?productUnit 
                ?procedureDetails
WHERE {
    # 1. Find all Chemical Reactions
    ?reaction rdf:type mds:ChemicalReaction ;
        cco:ont00001777 ?inputAddition ; #has process part
        cco:ont00001986 ?product ; # has output
        mds:procedureDetails ?procedureDetails.  
    ?inputAddition a mds:InputAddition .
    # 2. find a Reaction Type string
    ?typeResource rdf:type mds:ReactionType ;
        cco:ont00001916 ?reaction ; #designates
        cco:ont00001765 ?reactionType . #has text value
    # 3. find all components 
    ?component a mds:Component ;
        cco:ont00001841 ?inputAddition . #is input of
    # 4. find the smiles string for each component. 
    ?smilesResource a mds:SMILES ;
        cco:ont00001916 ?component ; #designates
        cco:ont00001765 ?smiles . #has text value
  # 5. find the reaction product    
    ?productMeasurement a mds:AnalyticalResult ;
        cco:ont00001808 ?product ; #is about
        cco:ont00001769 ?productPercent ; #has decimal value
        cco:ont00001863 ?productUnit . #uses measurement unit
    ?product a mds:Product .
    ?smilesproduct rdf:type mds:SMILES ;
        cco:ont00001916 ?product ; #designates
        cco:ont00001765 ?productSmiles . #has text value
    FILTER (?reactionType in ("Suzuki Coupling", "Suzuki-Miyaura cross-coupling", "Suzuki-Miyaura coupling"))
}
ORDER BY ?reactionType
		    \end{lstlisting}
		    \caption{SPARQL query to find all Suzuki coupling reactions (different variations of the named reaction) and input components, along with the temperature of the products and yields. }
			\label{fig:query3}
		\end{figure}
		\begin{enumerate} \itemsep -1pt
			\item \textit{Simple Factual Questions.} What is the temperature of reaction A? 
			This is illustrated in the SPARQL query (section \#8) in \textbf{Fig.~\ref{fig:query1}}. 
			A \textcolor{RoyalBlue}{?reaction} variable in the \texttt{mds:ChemicalReaction} class and a \textcolor{RoyalBlue}{?reactionEnvironment} variable in the \texttt{mds:ReactionEnvironment} class with an edge \texttt{\textcolor{BrickRed}{obo:BFO\_0000183}} (environs) between them are declared. 
			There is also a \textcolor{RoyalBlue}{?reactionTemp} variable in the \texttt{mds:ReactionTemperature} class with an edge \texttt{\textcolor{BrickRed}{obo:BFO\_0000196}} (bearer of) connecting to \textcolor{RoyalBlue}{?reactionEnvironment}. 
			The \textcolor{RoyalBlue}{?reactionTemp} variable is also connected to a \textcolor{RoyalBlue}{?temperaturemeasurement} in the \texttt{mds:TemperatureMeasurement} class via a \texttt{\textcolor{BrickRed}{cco:ont00001808}} (is subject of) edge. 
			The \textcolor{RoyalBlue}{?temperaturemeasurement} is connected to a temperature value and unit. 
			
			\item \textit{Classification Questions.} What is/are the reaction type(s) of one particular reaction? 
			This is illustrated in the SPARQL query (section \#2) in \textbf{Fig.~\ref{fig:query1}}. 
			A \textcolor{RoyalBlue}{?reaction} variable in the \texttt{mds:ChemicalReaction} class is connected to a \textcolor{RoyalBlue}{?typeResource} variable in \texttt{mds:ReactionType} class via a \texttt{\textcolor{BrickRed}{cco:ont00001916}} (designated by) edge. 
			The \textcolor{RoyalBlue}{?typeResource} variable is connected to the reaction type string. 
			
			\item \textit{Relationship Queries.} What are the products of these types of reactions? 
			This is illustrated in the SPARQL query (section \#9) in \textbf{Fig.~\ref{fig:query1}}. 
			Following similar logic, we query for all products (\textcolor{RoyalBlue}{?product} in \texttt{mds:Product class}) for \textcolor{RoyalBlue}{?reaction} via a \texttt{\textcolor{BrickRed}{cco:ont00001986}} (has output) edge. 
			We obtain the SMILES strings of the products using a \texttt{\textcolor{BrickRed}{cco:ont00001916}} edge. 
			
			\item \textit{Multi-hop Question.} What are the yields of a series of Suzuki coupling reactions? 
			This is illustrated in the SPARQL query (section \#5) in \textbf{Fig.~\ref{fig:query3}}. 
			The Suzuki coupling reactions are filtered out using the \texttt{FILTER (?reactionType in ("Suzuki Coupling"...))} command. 
			The yields are determined via a \textcolor{RoyalBlue}{?productMeasurement} variable in the \texttt{mds:AnalyticalResult} class that is connected to a \textcolor{RoyalBlue}{?product} via a \texttt{\textcolor{BrickRed}{cco:ont00001808}}. 
			\item \textit{Aggregation Questions.} What are the input components and products of Suzuki reactions in the chemical reaction knowledge graph? 
			This is illustrated in the SPARQL query (sections \#3 and \#5) in \textbf{Fig.~\ref{fig:query3}}. 
			The reactions are filtered for ``Suzuki Coupling'' and the input components and products are queried and their SMILES strings returned. 
			
		\end{enumerate}
		
		The competency questions can be answered using the \textbf{ChemRxnKG} and \textbf{mds:ChemRxn ontology}, indicating that the \textbf{mds:ChemRxn ontology is a comprehensive semantic model and the ChemRxnKG} is a robust graph for semantic data management of chemical reaction data. 
        We can demonstrate a simple rule-based inference, which is where statements or triples not explicitly stated but are inferred an ontology, with the ChemRxnKG and mds:ChemRxn ontology. 
        For example, we have two triples stating that a reaction setup precedes a chemical reaction and the chemical reaction precedes a reaction workup, it can be inferred that the reaction setup precedes the reaction workup. 
		
\section{\texttt{rxn-rdf-converter} for ChemRxnKG}\label{sec6}

	\texttt{rxn-rdf-converter} is an open-source Python package that we developed to utilize the \textbf{mds:ChemRxn ontology}, in the latest MDS-Onto v.0.3.1.71, to construct the ChemRxnKG from chemical reaction data. 
    The package is built with a simple workflow to lower the barrier of entry for domain researchers to semantic materials science.  
	It takes the ORD data and ord-schema as Google Protobufs and transforms them into Python dictionaries as an intermediate data structure. 
	\texttt{rxn-rdf-converter} generates instances of classes from the dictionaries and uses the relations defined in \textbf{mds:ChemRxn ontology} to connect the instances as RDF triples using W3C's \texttt{rdflib} cross-language library \cite{Boettiger2023}.  
	The triples are written and exported as \texttt{*.ttl} (``turtle'' files) or as \texttt{*.jsonld} (JSON-LD) files. 
    No reactions were discarded wholesale by the \texttt{rxn-rdf-converter}; however, reactions containing unparseable components or malformed Protobuf records were processed with logged error flags, yielding partial RDF graphs rather than silent omissions.
	In the next release, users will be able to pass the data in \texttt{.csv} files, pandas DataFrames, or Python dictionaries and conduct a mapping between the column headers and mds:ChemRxn ontology classes as arguments to the package to generate RDF triples as turtle or JSON-LD files. 
	The rxn-rdf converter can transform one reaction or a data set with hundreds to thousands of reactions, given available in-memory storage. 
	The package will sequentially process through each message within the ord-schema to extract the data and map them to the corresponding mds:ChemRxn ontology terms. 

\section{Case Study: Predicting Reaction Yield using Graph Neural Networks} \label{sec7}
    Predicting chemical reaction product yields directly from molecular structures and experimental conditions is a central goal in ML for chemistry, with potential to reduce reliance on trial-and-error laboratory experimentation. 
    To evaluate the practical utility of semantically structured reaction data extracted from our mds:ChemRxn ontology and ChemRxnKG framework, a hierarchical GNN, adapted from the HASolGNN molecular solubility model, was implemented to predict product yields at scale across reaction records retrieved from the ORD \cite{Fan2026}. 
    Yield prediction requires modeling the transformation of reactants into products, governed by stoichiometry, functional roles, and physical amounts, unlike solubility prediction, which requires pairwise solute-solvent interactions. 
    \begin{figure}[t!]
        \centering
        \includegraphics[width=\linewidth]{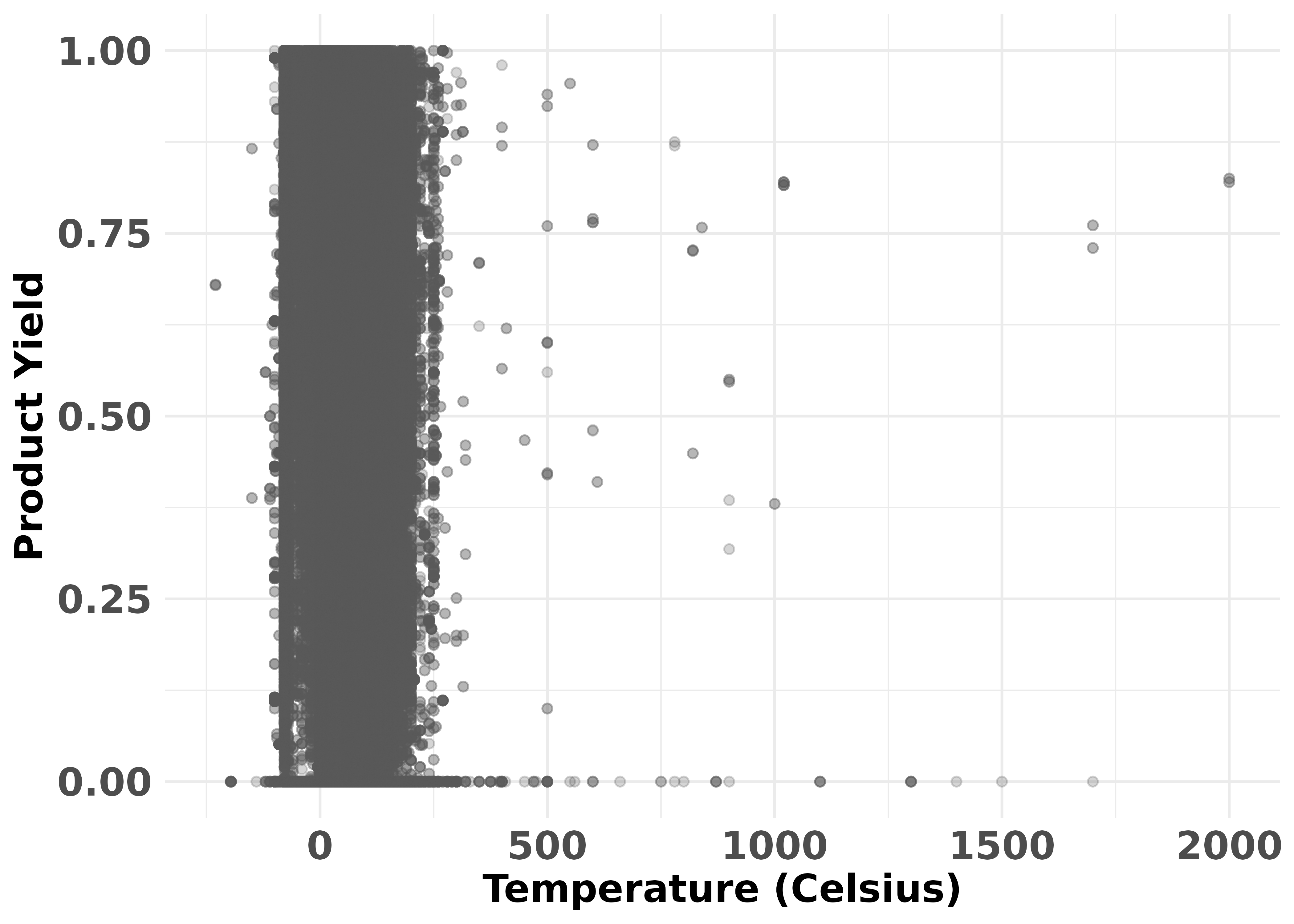}
        \caption{The distribution of reaction temperature versus product yield.}
        \label{fig:rxntemp}
    \end{figure}

    \begin{figure}[t!]
        \centering
        \includegraphics[width=\linewidth]{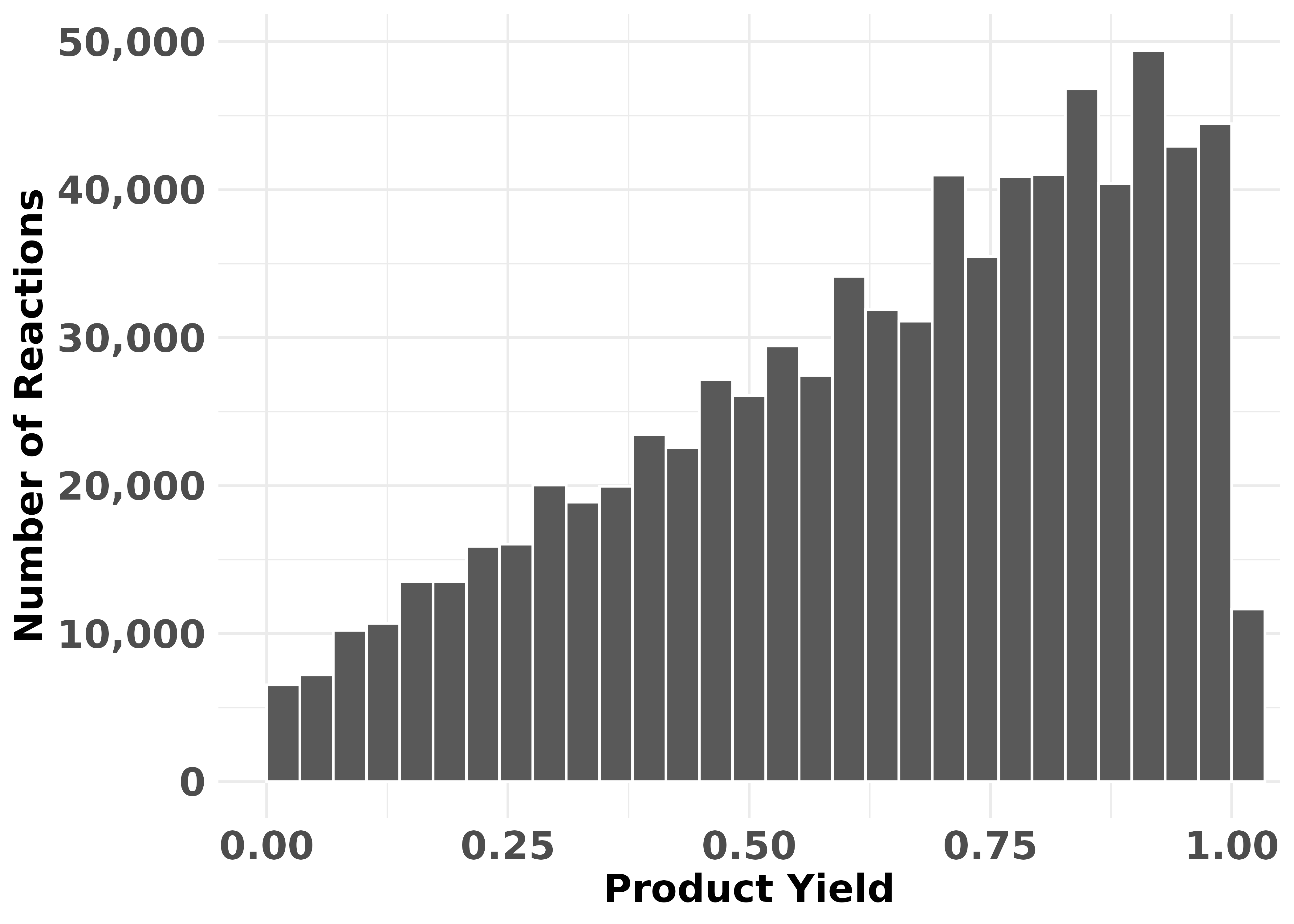}
        \caption{The number of reactions versus product yield.}
        \label{fig:rxncount}
    \end{figure}    
    \subsection{Dataset Curation}\label{sec71}

    \begin{figure*}[t!]
		\centering
		\includegraphics[width=0.9\linewidth]{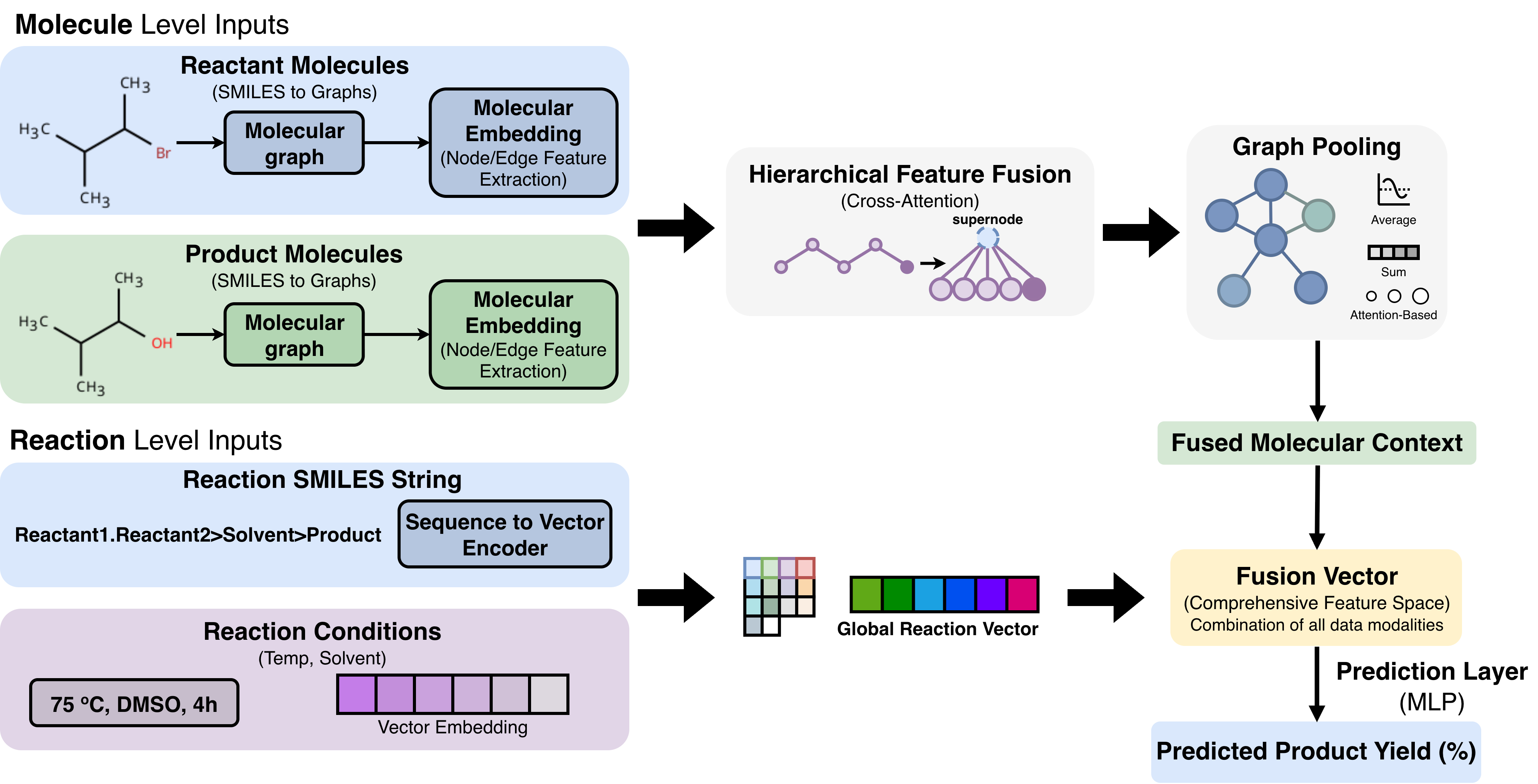}
		\caption{Hierarchical GNN model workflow for reaction product yield predictions.}
		\label{fig:gnn}
	\end{figure*}

    The initial dataset comprised 226,334 complete chemical reactions (reactants, products, amounts, and temperatures included), comprising 100,758 unique reactions, 102,660 unique products, and 185,027 total unique molecules. 
    Initial exploratory data analysis shows the distribution of reaction temperature and product yield (\textbf{Fig.~\ref{fig:rxntemp}}) where most reactions were done below 500\,\degree C. 
    The product yield in this dataset is biased towards higher yields as illustrated in the counts of reaction versus product yield in \textbf{Fig.~\ref{fig:rxncount}}. 
    Raw records queried from graphDB were processed and normalized: 
    \begin{enumerate} \itemsep -1pt
        \item Molar Quantity Normalization: Input amounts recorded in volume, mass, or molar units were standardized to moles. 
        \item Log-Transform Scaling: Reactant molar quantities varied from test tube scale to industrial batch scale, so they were transformed with natural logarithmic scaling. 
        \item Temperature Standardization: Reaction temperature units of Kelvin, Celsius, and Fahrenheit were converted to degrees Celsius, which produced 507 unique temperatures ranging from $-230$\,\degree{} to $2000$\,\degree. 
        \item Role Categorization \& Limiting Reagents: Components were one-hot encoded by reaction role (reactant, catalyst, solvent), and within each reaction the limiting factor was tagged with a binary indicator. 
        \item Quality Filtering: Invalid reporting with yields exceeding 100\% was removed to avoid impossible yield outcomes. 
    \end{enumerate}
    
    \subsection{Hierarchical GNN Architecture and Multimodal Fusion}\label{sec72}
    The model processes chemical reaction data across three hierarchical tiers: atom and bond level, molecular level, and global reaction level illustrated in \textbf{Fig.~\ref{fig:gnn}}.
    For the atom and bond level, molecular graphs were constructed from SMILES strings, with the nodes and edges featurized with varying information about the atoms and bonds themselves. 
    Initial message passing was performed with a Graph Attention Network driven by multi-head attention. 
    The atom and bond embeddings were aggregated into a molecular ``supernode,'' creating the molecular level. 
    These were contextualized with their amounts, roles, and limiting reagent tags. 
    The molecule supernodes were contextualized through an attentional aggregation pooling layer to represent the reaction environment as a single vector, along with the standardized temperature vector. 
    The final fused reaction vector was passed to an MLP head with a Sigmoid activation function to predict the target product yield.     

    \subsection{Results and Transfer Learning Evaluation}\label{sec73}
    The model was evaluated using an 80/10/10 train/validation/test split of the curated ORD dataset. 
    Incorporating featurized atomic descriptors and molecular context improved the $R^2$ from $< 0.20$ in the baseline testing to $R^2$ of 0.30675 and MAE of 0.16118. 
    This low score across the uncurated ORD dataset reflects dataset heterogeneity, reporting noise, and missing reaction context pulled, such as reaction time, varying temperature, and time-based reagent addition.
    To evaluate model transferability to a more controlled experimental domain, the pre-trained GNN weights were fine-tuned on a specialized dataset of 534 Suzuki-Miyaura cross-coupling reactions by Nicholas H. Angello et al. \cite{Angello_2022}.
    This benchmark dataset contained reactant and product SMILES, temperature, and yield, but lacked molar quantities and reaction SMILES strings. 
    \begin{figure}[t!]
		\centering
		\includegraphics[width=\linewidth]{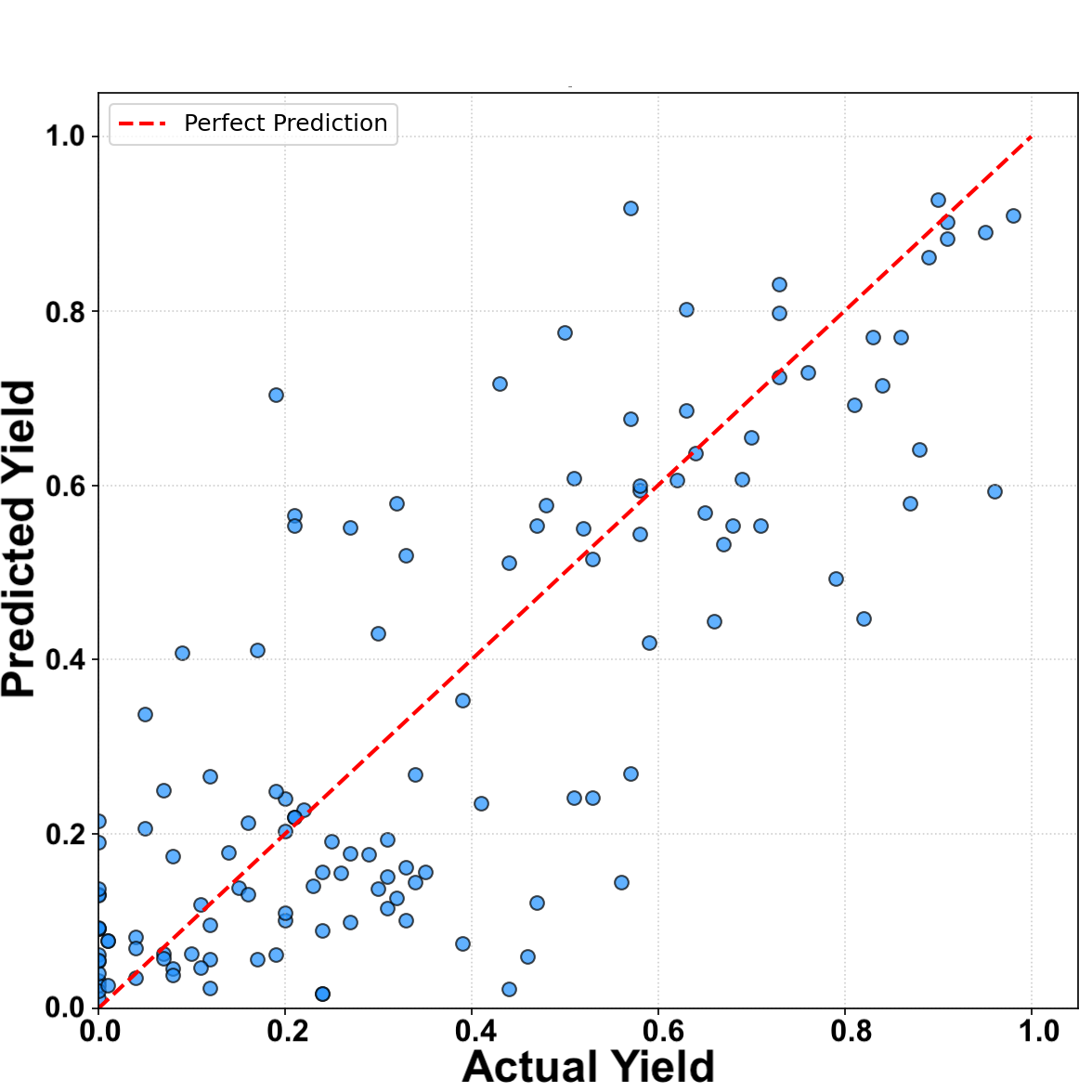}
		\caption{Results of the fine-tuning for 534 Suzuki-Miyaura cross-coupling reactions, improving the $R^2$ from 0.30675 to 0.64234}
		\label{fig:suzuki}
	\end{figure}
    Thus, input quantities were omitted, and reaction strings in the form of \texttt{reactants.reactants>{}>product} were generated. 
    On a 75/25 train/test split with unfrozen weights and a low learning rate, performance improved: $R^2$ increased from 0.30675 to 0.64234, and MAE decreased from 0.16118 to 0.12889 (\textbf{Fig.~\ref{fig:suzuki}}). 
    This increase in predictive accuracy demonstrates the value of pre-training on a broader set of ontology-grounded data (e.g., ChemRxnKG), showing that general chemical representations transfer effectively to more specific reaction domains.

    \begin{figure}[t!]
		\centering
		\includegraphics[width=\linewidth]{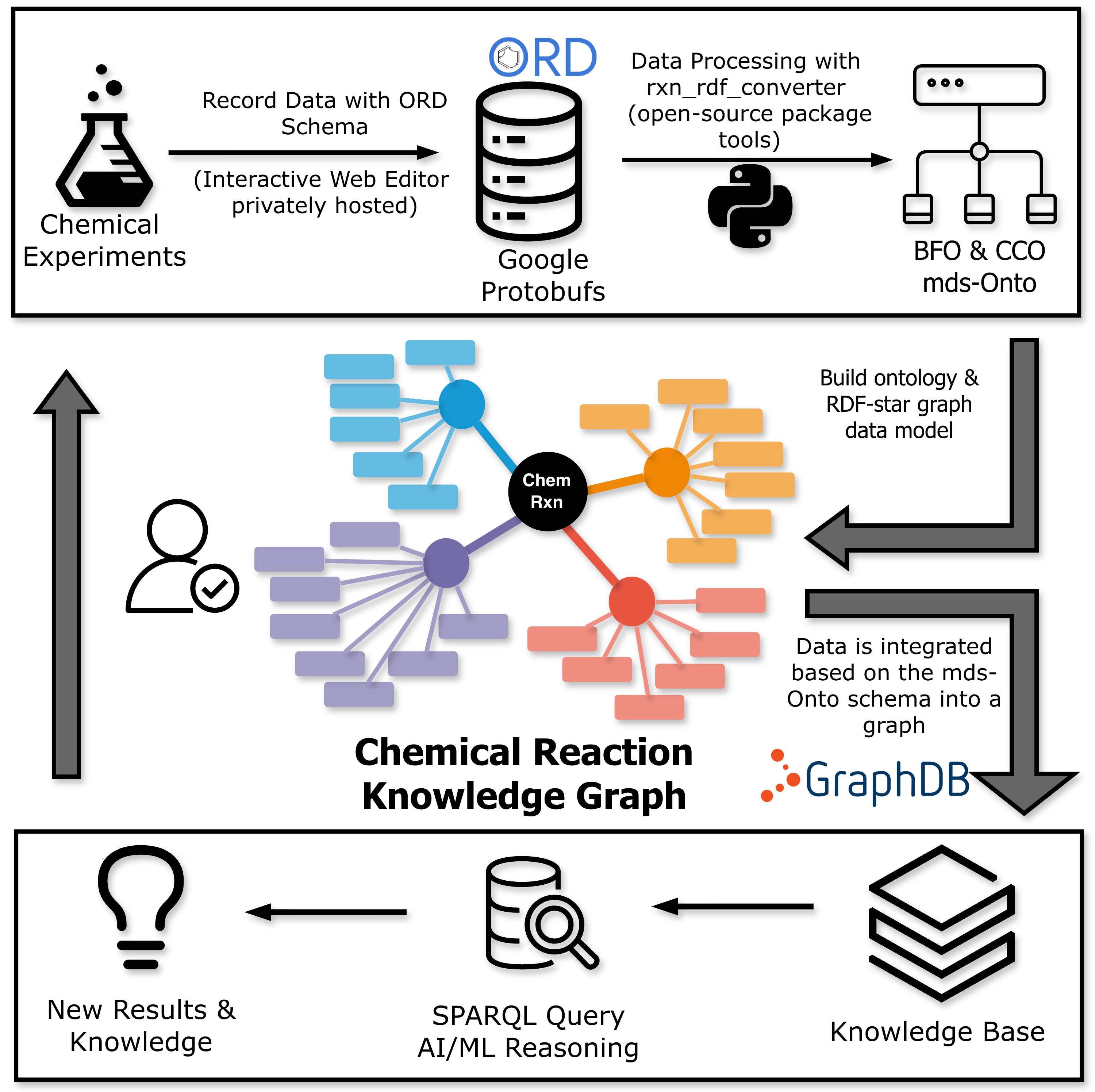}
		\caption{Semantic data management workflow using historical reaction data to construct a chemical reaction knowledge graph (ChemRxnKG). }
		\label{fig:workflow}
	\end{figure}
\section{Conclusions}\label{sec8}
	In this work, we outline a comprehensive workflow to manage and link chemical reaction data with complete metadata and context into graph data (\textbf{Fig.~\ref{fig:workflow}}). 
	We introduce \textbf{ChemRxnKG}, a chemical reaction knowledge graph using open-source historical reaction data from ORD, which uses the \textbf{mds:ChemRxn ontology} as the semantic data model to store and manage complex and heterogeneous chemical reaction data. 
	The ChemRxnKG, with its structured classes and data instances, provides important semantics and the appropriate context for users to work with chemical data at scale for various of learning tasks.
	The mds:ChemRxn ontology, an integral component of the MDS-Onto Open framework, has been developed to be consistent and interoperable with BFO, the obo ecosystem, and CCO as the top-level and mid-level ontologies, respectively. 
	The mds:ChemRxn ontology is a complex semantic model describing the intricate process of a chemical reaction from preparing inputs and glassware to analyzing the quantity and quality of products. 
    The ChemRxnKG uses mds:ChemRxn ontology to provide a critical grounding mechanism for chemists and non-chemists to discuss and describe chemical reactions, input compounds, and products without ambiguity. 
	The semantic data management with ChemRxnKG workflow enables chemists, material scientists, and similar researchers in the field to autonomously document, track, and query detailed metadata and data about historical reactions. 
	This work focuses on a new type of workflow for managing complex and heterogeneous data in the Chemistry realm beyond the use of traditional relational databases and isolated \texttt{.csv} or spreadsheets. 
	The SDM framework using RDF linked data in ChemRxnKG is an incredibly powerful tool for transforming isolated chemical reaction data into interoperable, linked data. 
    We demonstrate the use of a subset of reactions in ChemRxnKG in a hierarchical graph neural network model to predict reaction yields.
    This work fills a critical need for harvesting and transforming legacy and future data for a range of scientific studies beyond the initial hypothesis question. 
    The paper illustrates the need for an ontology schema to ground reaction data given the multiple systems for categorizing and describing reactions and molecules and the complex and heterogeneous nature of data in the chemistry domain.

\section*{Author contributions}
	QDT and RHF identified the opportunity of ORD for deep learning and semantic reasoning over chemical reactions, to advance molecular discovery. 
	RHF and LSB secured funding and support for the project. 
	QDT designed the package and ontology graph data model. 
    MF built the GNN and analyzed the results.
	HS, BL, OS and EB assisted with coding, testing, and documentation. 
	All authors reviewed the manuscript.

\section*{Conflicts of interest}
	There are no conflicts to declare.

\section*{Data availability}

	The \texttt{rxn-rdf-converter} Python package is available under MIT license at: \href{https://github.com/cwru-sdle/rxn-rdf-converter}{https://github.com/cwru-sdle/rxn-rdf-converter} (GitHub) and \href{https://pypi.org/project/rxn-rdf-converter/}{https://pypi.org/project/rxn-rdf-converter/} (PyPI). 
	A documentation for using the package is available at: \href{https://rxn-rdf-converter.readthedocs.io/en/latest/}{https://rxn-rdf-converter.readthedocs.io/en/latest/}. 
	The original dataset used in this work is available from \cite{Coley2021}. 
	The ChemRxnKG (JSON-LDs) is available at Open Science Foundation:  \href{https://doi.org/10.17605/OSF.IO/5ECSF}{https://doi.org/10.\-17605/OSF.IO/5ECSF}.
    MDS-Onto Open Open-Source Project including the ontology and toolbox can be found at \href{https://cwrusdle.bitbucket.io/}{https://cwrusdle.bitbucket.io/}.

\section*{Acknowledgements}
	This material is based on research in the Materials Data Science for Stockpile Stewardship Center of Excellence (MDS$^3$-COE), and RHF, LSB, HS, QDT, HS, BL, OS, MF were supported by the Department of Energy's National Nuclear Security Administration under Award Number DE-NA0004104. 
	This work made use of the High Performance Computing Resource in the Core Facility for Advanced Research Computing at Case Western Reserve University. 
	This work is based upon work supported by the U.S. National Science Foundation (NSF), Office of Advanced Cyberinfrastructure (OAC), Major Research Instrumentation, under Award Number 2117439.

\bibliography{rsc} 
\bibliographystyle{rsc} 
\end{document}